\documentclass[10pt,twocolumn,letterpaper]{article}
\usepackage{times}
\usepackage[dvipsnames]{xcolor}
\usepackage{graphicx,amsmath,amssymb,booktabs}
\usepackage[numbers,sort&compress]{natbib}
\usepackage[format=plain,labelformat=simple,labelsep=period,font=small]{caption}
\usepackage{cuted}
\usepackage[shortlabels,inline]{enumitem}
\setlist[itemize]{noitemsep,leftmargin=*,topsep=0em}
\setlist[enumerate]{noitemsep,leftmargin=*,topsep=0em}
\usepackage[T1]{fontenc}
\usepackage{microtype}
\usepackage{array,multirow,fvextra,needspace,placeins,xurl}
\definecolor{deltaUp}{HTML}{216B48}
\definecolor{deltaDown}{HTML}{A13232}
\definecolor{linkblue}{rgb}{0.21,0.49,0.74}
\usepackage[pagebackref,breaklinks,colorlinks,allcolors=linkblue,bookmarksnumbered=true]{hyperref}
\newlength{\availabletablewidth}

\makeatletter
\renewcommand{\@maketitle}{%
  \newpage\null\vskip 14.05pt
  \begin{center}
    {\Large\bfseries\@title\par}
    \vskip 11pt
    {\large\lineskip .5em\begin{tabular}[t]{c}\@author\end{tabular}\par}
    \vskip 4pt
    {\small\paperresources\par}
  \end{center}}
\renewenvironment{abstract}{%
  \centerline{\large\bfseries Abstract}\vspace*{12pt}\noindent\itshape\ignorespaces
}{\vspace*{12pt}}
\font\sectionfonttwo=ptmb scaled 1100
\renewcommand{\@seccntformat}[1]{\csname the#1\endcsname.\nobreakspace}
\renewcommand{\section}{\@startsection{section}{1}{\z@}%
  {-10pt plus -2pt minus -2pt}{7pt}{\normalfont\large\bfseries}}
\renewcommand{\subsection}{\@startsection{subsection}{2}{\z@}%
  {-8pt plus -2pt minus -2pt}{5pt}{\sectionfonttwo}}
\renewcommand{\subsubsection}{\@startsection{subsubsection}{3}{\z@}%
  {-6pt plus -2pt minus -2pt}{3pt}{\normalfont\normalsize\bfseries}}
\newcommand{\runinheading}[1]{\@startsection{paragraph}{4}{\z@}%
  {-.5em}{-.5em}{\normalfont\normalsize\bfseries}*{#1.}}
\makeatother

\newcommand{\appendixheading}[1]{\twocolumn[{%
  \pdfbookmark[0]{#1}{appendix.title}%
  \centering\Large\textbf{\papername}\\[0.5em]#1\\[1em]}]}

\newcommand{\papername}{GUI-TELL: Explaining Actions from GUI Interaction Logs}
\hypersetup{pdftitle={\papername},pdfauthor={Weiming Zhang, Haocheng Yang, Disheng Xiao, Haiming Jin, Kai Zhang, Yuling Wang, Kai Ying},pdfdisplaydoctitle=true}
\title{\papername}
\author{Weiming Zhang\textsuperscript{1}\quad Haocheng Yang\textsuperscript{2}\quad Disheng Xiao\textsuperscript{1}\quad Haiming Jin\textsuperscript{1}\\
Kai Zhang\textsuperscript{2}\quad Yuling Wang\textsuperscript{3,*}\quad Kai Ying\textsuperscript{1,*}\\[2pt]
{\small\textsuperscript{1}Shanghai Jiao Tong University\qquad\textsuperscript{2}Tsinghua University\qquad\textsuperscript{3}Hangzhou Dianzi University\qquad\textsuperscript{*}Corresponding authors}}
\newcommand{\platformicon}[1]{\raisebox{-0.12em}[0pt][0pt]{\includegraphics[height=0.88em]{#1}}\kern0.35em}
\newcommand{\paperresources}{%
  \href{https://github.com/GUIACE/GUI-TELL}{\platformicon{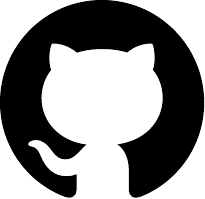}GitHub}\qquad
  \href{https://huggingface.co/GUI-ACE-Anonymous}{\platformicon{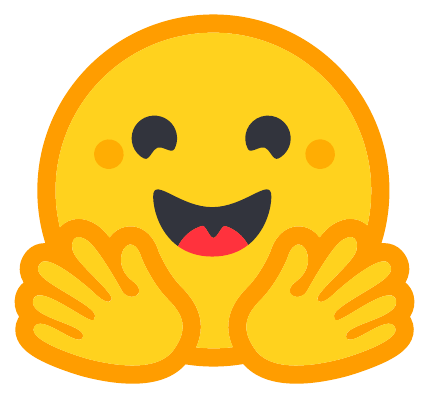}Hugging Face}}
\date{}
\begin{document}
\maketitle

\begin{abstract}
Graphical user interface (GUI) interaction logs record screenshots and actions but often lack descriptions of what each action targets and does. Recovering these descriptions at low cost can support agent training and user behavior analysis. Existing methods use external element boxes or screenshots before and after an action to help general vision-language models (VLMs) identify its target. However, element boxes may fail to match the complete functional unit receiving the action. These auxiliary inputs are not always available, and their acquisition and processing incur overhead in addition to large-model inference costs. We introduce ActionScope, the smallest complete user interface (UI) region receiving an action, and use it to train GUI-TELL (Target Explanations through Learned Localization), a compact VLM that takes a single screenshot, action parameters, and available text from the previous step. In one autoregressive sequence, GUI-TELL generates target and purpose descriptions conditioned on its predicted ActionScope bounding box field. We train 1.3B and 8B variants using region and semantic supervision from the TELL-Curator annotation pipeline. On an evaluation set with human-verified annotations, TELL-1.3B and TELL-8B achieve 92.50\% and 94.54\% joint semantic accuracy, respectively, outperforming the evaluated general VLMs under the same input conditions. With the explanation model fixed, predicted ActionScope boxes yield more accurate descriptions than conventional element boxes. Ablations show that ActionScope supervision improves semantic accuracy. Models trained on instructions reconstructed from TELL descriptions match or outperform those trained on the original instructions from humans and large models for GUI navigation and grounding.

\end{abstract}

\begin{figure*}[t]
\centering
\includegraphics[width=\linewidth]{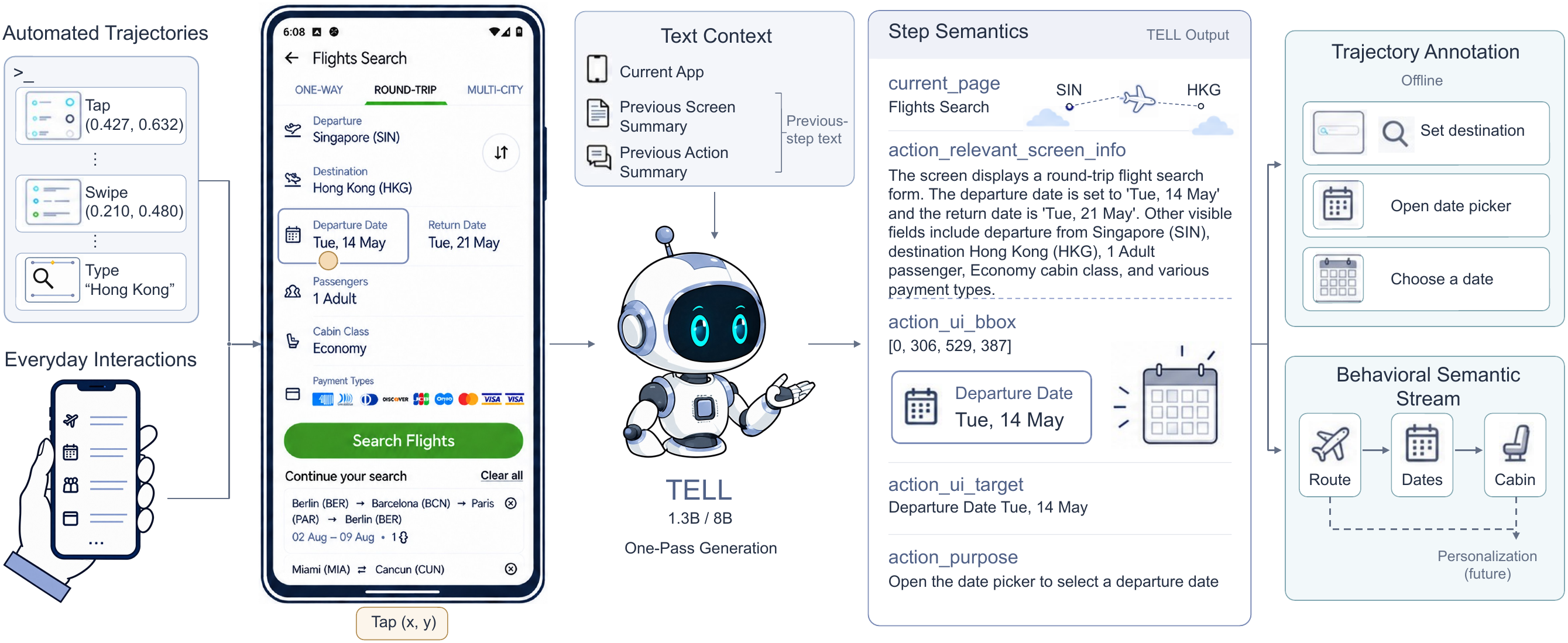}
\caption{GUI action explanation with TELL. UI and downstream examples are illustrative.}
\label{fig:overview}
\end{figure*}

\raggedbottom
\section{Introduction}\label{sec:1}

Graphical user interface (GUI) interaction logs record screenshots and actions, often without explaining which interface element each action targets or what it does. These descriptions can provide training supervision for GUI agents and support user behavior analysis for preference extraction and proactive assistance \citep{yang2026fingertip,lyu2026personalalign}. Scalable annotation calls for lower costs while maintaining quality. Sensitive information in interaction records motivates local processing, while proactive assistance calls for low end-to-end latency. We therefore study small models for action explanation to reduce annotation costs and latency and support future deployment on user devices.

When explaining actions from coordinates and a single screenshot, general vision-language models (VLMs) can struggle to map numerical coordinates to screenshot locations. They also struggle to identify the complete functional unit receiving the action among local content, independent child controls, and parent containers. Errors in coordinate mapping or recipient identification can redirect descriptions to the wrong user interface (UI) element, causing action target drift. To aid target identification, existing semantic annotation methods provide VLMs with external element boxes, screenshots before and after actions, or both, together with action parameters \citep{lu2025guiodyssey,sun2025osgenesis,lin2025guirewalk}. Element boxes can come from a webpage's Document Object Model (DOM), an application's accessibility tree, or detection and segmentation models. They provide candidate locations, while screenshot pairs provide evidence of interface changes.

However, both types of auxiliary input have limitations in availability and usefulness. Some applications or environments do not expose a DOM or accessibility tree. Detection and segmentation models may also fail to produce a candidate box matching the action location. Even when available, a box may cover only part of the receiving unit or include unrelated controls. For screenshot pairs, the second image may not accurately reflect the action's effect if captured too early or too late. Even with appropriate timing, the images may offer little guidance when an action produces no visible feedback or different controls cause similar changes. Moreover, acquiring and processing either type of auxiliary input adds overhead. Together with the inference cost of large models, this overhead limits annotation at scale and use on local devices.

To reduce action target drift with readily available inputs, we introduce ActionScope, the smallest complete UI region receiving an action. ActionScope supervision teaches the model to identify the entire functional unit that receives the action. We train GUI-TELL (Target Explanations through Learned Localization), a compact VLM for action explanation (Figure~\ref{fig:overview}), using region and semantic annotations from the TELL-Curator pipeline. It predicts an ActionScope bounding box field before generating target and purpose descriptions conditioned on that field and the original inputs. At inference, GUI-TELL takes a single screenshot, action parameters, and available text from the previous step.

Experiments show that TELL explains actions more accurately than the evaluated strong general VLMs under the same input conditions and maintains high accuracy on unseen applications and under different history conditions. Compared with conventional element boxes, TELL's predicted ActionScope regions better match the regions receiving actions and support more accurate explanations. Supervision ablations show that ActionScope supervision improves semantic accuracy, while bounding box interventions show that the box field affects subsequent descriptions. Training with instructions reconstructed from TELL descriptions yields comparable or better GUI navigation and grounding performance than training with original dataset instructions from humans and large models.

\section{Related work}\label{sec:2}

\runinheading{Semantic annotation and user behavior understanding} In GUI training data construction, AndroidControl and Widget Captioning use human annotation to provide task and step instructions and widget descriptions, respectively \citep{li2024androidcontrol,li2020widget}. AMEX, AitZ, and GUIOdyssey combine human data collection and review with large proprietary VLMs to add descriptions of screens and element functions, action explanations, or step instructions \citep{chai2025amex,zhang2024aitz,lu2025guiodyssey}. For user behavior understanding, PersonalAlign uses intent descriptions written by users \citep{lyu2026personalalign}. Small Models, Big Results and GUIDE use VLMs to analyze interaction records or screen recordings to understand user behavior and needs \citep{cohen2025small,yang2026guide}. Human annotation and inference with large models make semantic acquisition costly. For some methods, applicability and interpretation accuracy also depend on the availability and quality of DOM or accessibility tree information or multiple screenshots. Reliance on large models further complicates real-time processing and local deployment to protect interaction privacy.

\runinheading{GUI grounding and captioning} GUI grounding locates elements from descriptions, as in SeeClick \citep{cheng2024seeclick} and UGround \citep{gou2025uground}. Captioning describes the content and function of specified controls or regions, as in Widget Captioning \citep{li2020widget} and Spotlight \citep{li2023spotlight}. AutoGUI \citep{li2025autogui} and Ferret-UI \citep{you2024ferretui} also train models to describe UI elements specified by points. In our evaluation, however, both models achieve low joint semantic accuracy on point actions (Figure~\ref{fig:main-results}). We supervise ActionScope prediction to associate subsequent descriptions with the complete UI region receiving the action. Appendix~\ref{app:E} provides further comparisons with related work.

\section{Method}\label{sec:3}

TELL-Curator provides region and semantic labels under a shared ActionScope definition, jointly supervising TELL's target localization and local function explanation.

\begin{figure*}[!t]
\centering
\includegraphics[width=\linewidth]{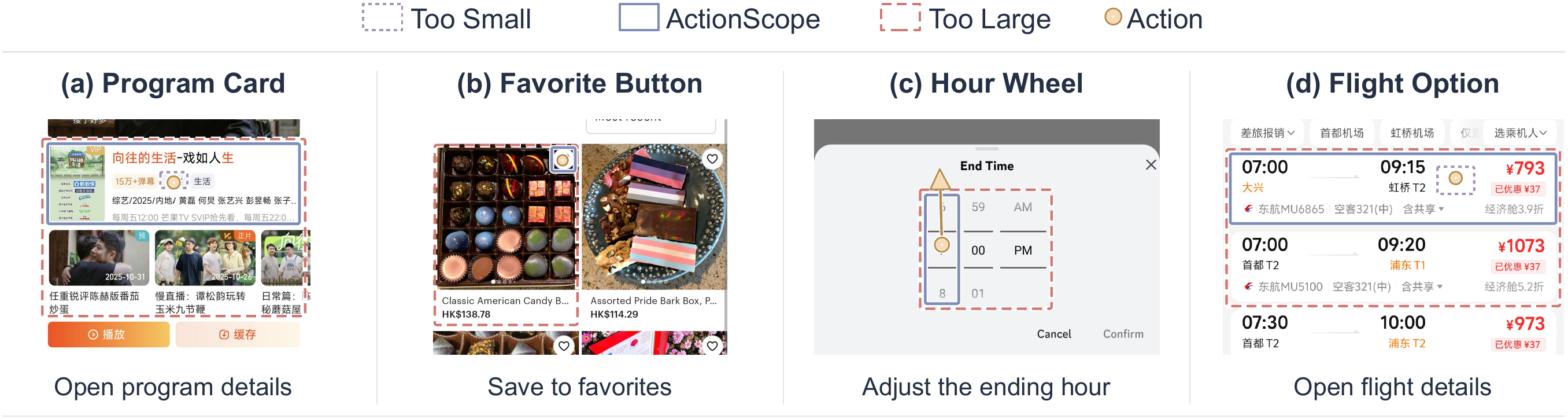}
\caption{ActionScope examples. Dashed boxes indicate undersized or oversized regions.}
\label{fig:actionscope}
\end{figure*}

\subsection{TELL with ActionScope supervision}\label{sec:3.1}

TELL predicts an ActionScope bounding box from a single screenshot and action evidence, then conditions its target and purpose descriptions on that field.

\runinheading{Single-image input} TELL takes $X=(I,a,h)$, where $I$ is a single screenshot selected for the action type (Table~\ref{tab:1}), $a$ contains the action type and available parameters, and $h$ contains the previous step's screen and action descriptions when available (previous-step context). GUI controls communicate their functions to users through text, icons, layout, and visible states, and controls of the same type often share interaction semantics. Once the target is correctly identified, a single screenshot with page context and available previous-step context usually suffices to describe the target UI element and the action's local function. Using one screenshot avoids capturing, pairing, and encoding an additional screenshot of the interface state, reducing waiting time and visual processing overhead for continuous action explanation and resource-constrained local inference.

\runinheading{ActionScope definition and supervision} ActionScope is the smallest complete UI region corresponding to the functional unit that actually receives the action (Figure~\ref{fig:actionscope}). If local content has no independent interactive function and its container receives the action, we select the complete parent container. If an independent child control receives the action, we select that control. In layered interfaces, the receiving unit is determined by the layer that the action reaches. We represent ActionScope by a bounding box $b=[x_1,y_1,x_2,y_2]$ in a coordinate system normalized to the range 0 to 1000.

TELL generates five fields in order. Let $C$ group the current page and action-relevant screen descriptions, and let $B$ denote the serialized box $b$. The target description $T$ identifies the UI object receiving the action, while the purpose description $P$ explains the action's immediate function in the current interface. With parameters $\theta$, the output distribution factorizes as

\begin{equation}
\begin{aligned}
p_\theta(C,B,T,P\mid X)
&=p_\theta(C\mid X)\,p_\theta(B\mid X,C)\\
&\quad\times p_\theta(T,P\mid X,C,B).
\end{aligned}
\label{eq:ace-factorization}
\end{equation}
The screen fields provide context without selecting the recipient. After predicting $B$, the model generates $T,P$ conditioned on $B$, $X$, and preceding fields.

\begin{table}[htbp]
\centering\small\setlength{\parskip}{0pt}
\caption{Localization evidence and ActionScope for each action type.}
\label{tab:1}
\begingroup
\small
\setlength{\tabcolsep}{3pt}
\setlength{\availabletablewidth}{\dimexpr\linewidth-12pt\relax}
\begin{tabular}{@{}>{\raggedright\arraybackslash}p{0.1300\availabletablewidth}>{\raggedright\arraybackslash}p{0.4000\availabletablewidth}>{\raggedright\arraybackslash}p{0.4700\availabletablewidth}@{}}
\toprule
\textbf{Action} & \textbf{Evidence} & \textbf{ActionScope} \\
\midrule
\textbf{Point} & Action coordinates and type & Control or container containing the action point \\
\textbf{Type} & Previous click, visible text, and editing state & Editable region that receives the text \\
\textbf{Swipe} & Start and end points & Gesture-receiving region containing the start point \\
\bottomrule
\end{tabular}
\endgroup
\par\vspace{3pt}{\small\raggedright Note: Point includes clicks and long presses. Point and Swipe use the screenshot before the action; Type uses the screenshot after text entry.\par}
\par
\end{table}

\runinheading{Training and inference} TELL-1.3B uses MiniCPM-V-4.6, which supports 16x visual token compression and mobile deployment \citep{openbmb2026minicpmv46}; TELL-8B uses the larger Qwen3-VL-8B \citep{bai2025qwen3vl}. We first adapt both backbones on public GUI data using low-rank adaptation (LoRA) \citep{hu2022lora} to develop GUI understanding, then merge the adapters to obtain GUI-adapted backbones. We fine-tune their language components with newly initialized LoRA adapters on TELL-Curator annotations. We include training examples with missing or mismatched history, retaining the current action's region and semantic labels, to reduce history error propagation and encourage the model to rely primarily on the current screenshot and action parameters.

With the final adapters merged, each model encodes the unmarked screenshot once at inference and generates all five fields in a single autoregressive sequence.

\begin{figure*}[!t]
\centering
\includegraphics[width=\linewidth]{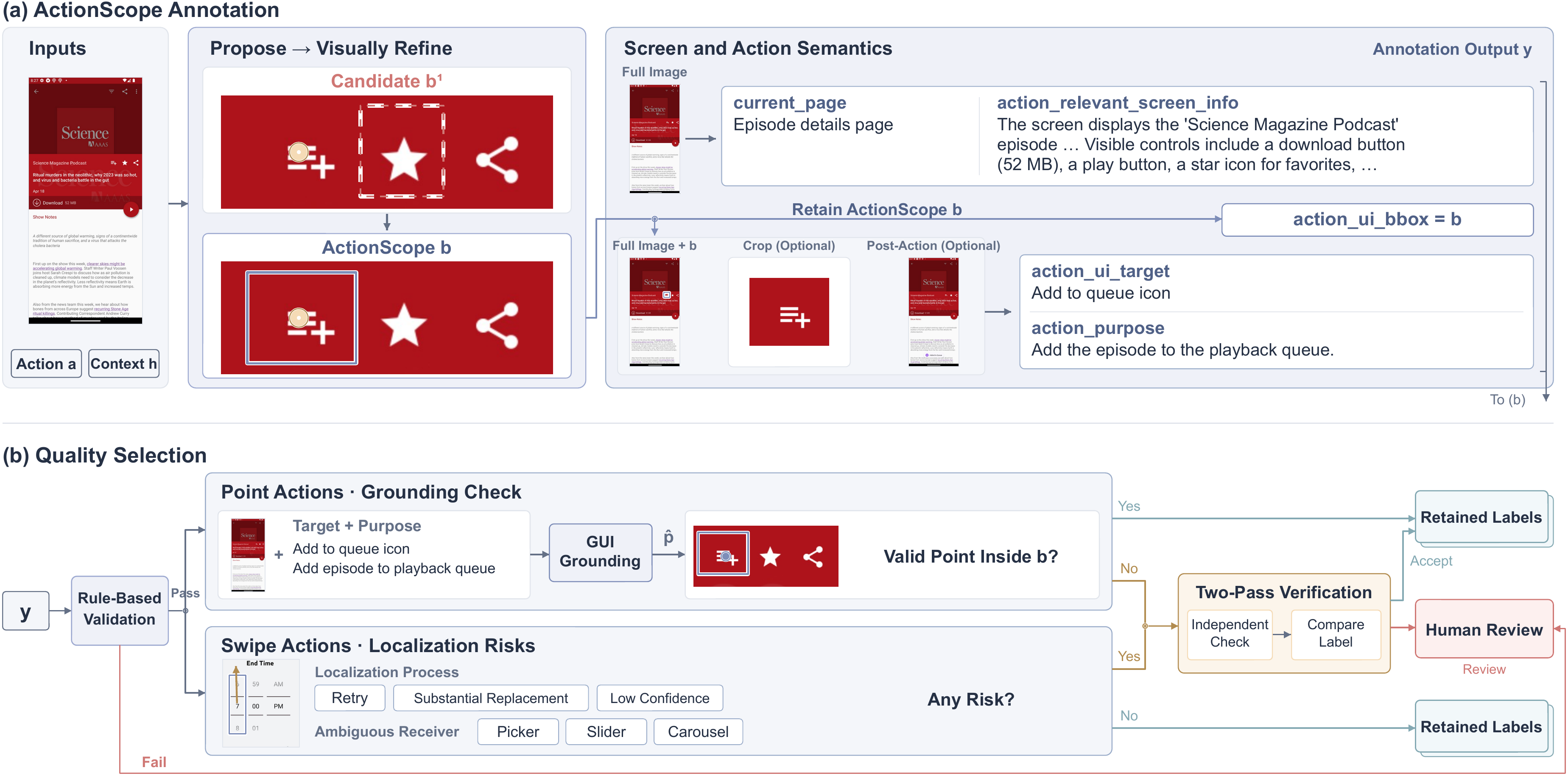}
\caption{TELL-Curator annotation pipeline.}
\label{fig:curator}
\end{figure*}

\subsection{TELL-Curator annotation pipeline}\label{sec:3.2}

TELL-Curator first localizes and refines the action region, then generates separate screen and action descriptions and filters the resulting annotations (Figure~\ref{fig:curator}).

\textit{Stage 1: Candidate localization.} A localization model proposes a candidate box $b^{(1)}$ from the screenshot, action, and available previous-step context.

\textit{Stage 2: Visual correction.} An initial box may contain the action point yet cover only part of the target, include unrelated controls, or select the wrong level of the UI hierarchy. We draw the initial box and any necessary action markers on the input screenshot. Using the ActionScope criteria, the model identifies the target by distinguishing foreground from background and independent child controls from parent containers. It then retains, expands, shrinks, or replaces the region to obtain the final box $b$. The final box is checked for validity and action containment; samples that fail these checks are referred for manual review.

\textit{Stage 3: Separate screen and action annotation.} To prevent region markers from being described as interface content, we generate screen and action descriptions separately. The screen pass uses the unmarked full screenshot to describe the current page and visible information relevant to the action. The action pass uses the full screenshot with ActionScope marked and any necessary region crop to generate target and purpose descriptions, optionally consulting a post-action screenshot. The two outputs and the bounding box form a five-field annotation. Unresolved content inconsistencies or marker contamination trigger manual review.

\textit{Stage 4: Quality filtering by risk.} We first apply rule-based validation to check field completeness, format, and bounding box validity. For point actions and swipes, we also check that the box contains the action point or swipe start point, respectively. Samples that fail validation are referred for manual review.

For point actions that pass, a GUI grounding model predicts a location from the unmarked screenshot and the target and purpose descriptions. Invalid predictions or points outside ActionScope trigger verification. Swipes trigger verification when localization is uncertain or involves easily confused local controls.

For each flagged sample, the annotation verifier independently identifies the recipient and function from the screenshot and action, then checks the annotation against this assessment. Samples that pass this verification retain their original annotations, and the others are referred for manual review. Samples without risk flags are retained automatically. Appendix~\ref{app:B} provides annotation rules and pipeline analyses, and Appendix~\ref{app:F} collects the prompt templates used throughout the study.

\section{Experiments}\label{sec:4}

We first evaluate annotation quality, then TELL's action explanation performance, and finally the utility of its annotations for downstream training. All models are evaluated in non-thinking mode.

\subsection{Data and evaluation protocol}\label{sec:4.1}

We use TELL-Curator to generate region and semantic annotations for GUI interaction records. Humans annotate the 4,791 actions for which automatic annotation fails or is rejected by quality filtering. We then audit 1,000 randomly sampled records from the final training set, preserving the proportions of action types. Both the region and semantics are correct in 98.3\% of these records. The training set contains 196,761 unique actions and 298,503 Chinese and English annotation records.

We select 2,166 actions covering diverse applications, action types, and targets, with a nearly 1:1 ratio of Standard to Hard samples. We split them into disjoint development (500) and evaluation (1,666) sets. The development set supports pipeline refinement and stage analysis; the evaluation set assesses Curator annotations and action explanation models. Humans inspect and correct every region and semantic annotation in both sets to form references. Development and evaluation actions are excluded from training, and the evaluation and training sets share no screenshots.

Standard samples have readily identifiable action targets and functions. Hard samples involve identifying small targets, distinguishing similar controls, resolving which parent, child, foreground, or background element receives the action, and discerning subtle differences in state or function.

To further test generalization across applications, we construct a supplementary evaluation covering 110 applications absent from TELL's training data. Randomly sampled from AndroidControl \citep{li2024androidcontrol}, it contains 888 scored actions in 359 complete trajectories and evaluates action explanation on unseen applications under different history conditions.

Annotation and model evaluations use two checks. Target verification checks whether the target field identifies the UI element receiving the action, independently of the generated purpose. This prevents broad functional descriptions or supplementary information in the purpose field from masking target errors. Joint semantic assessment evaluates whether both fields together correctly describe the object and function, allowing complementary information. Point actions and swipes pass only if both checks succeed, whereas typing is assessed through joint semantic assessment alone.

Each check has two stages. A language model first compares relevant fields with human-verified references, accepting semantically equivalent descriptions and rejecting clear semantic contradictions. Only uncertain cases proceed to visual review by a VLM using screenshots and action parameters.

Joint semantic accuracy is the fraction of samples passing the applicable checks, excluding factual accuracy of the screen fields and ActionScope box geometry. To assess evaluation reliability, we select 100 actions by stratified random sampling over action type and difficulty and collect 300 responses from three models. Final evaluation decisions agree with human judgments on 99.33\% of responses (298/300). Appendix~\ref{app:A} details data sources and splits, difficulty criteria, and the evaluation procedure and reliability checks.

\subsection{TELL-Curator annotation quality}\label{sec:4.2}

The pipeline uses Qwen3.5-35B-A3B for localization and semantic generation and Qwen3.5-122B-A10B for annotation verification \citep{qwen2026qwen35}. POINTS-GUI-G \citep{zhao2026pointsguig} performs grounding-based consistency checks. On the development set, the complete pipeline achieves 97.95\% accuracy among retained annotations at 97.40\% coverage.

We evaluate the pipeline on 1,666 held-out actions using the procedure, prompts, and filtering rules established during development. We score outputs before human correction or completion.

In Table~\ref{tab:2}, Direct generates all five fields without an auxiliary box. Initial region uses the Stage 1 candidate box for separate screen and action annotation in Stage 3. Corrected region further applies the visual correction in Stage 2. The complete pipeline adds Stage 4 quality filtering to Corrected region.

\begin{table}[htbp]
\centering\small\setlength{\parskip}{0pt}
\caption{TELL-Curator joint semantic accuracy (\%) on 1,666 evaluation actions, comprising 924 Standard and 742 Hard samples.}
\label{tab:2}
\begingroup
\small
\setlength{\tabcolsep}{3pt}
\setlength{\availabletablewidth}{\dimexpr\linewidth-18pt\relax}
\begin{tabular}{@{}>{\raggedright\arraybackslash}p{0.5200\availabletablewidth}>{\centering\arraybackslash}p{0.1700\availabletablewidth}>{\centering\arraybackslash}p{0.1500\availabletablewidth}>{\centering\arraybackslash}p{0.1600\availabletablewidth}@{}}
\toprule
\textbf{Setting} & \textbf{Standard} & \textbf{Hard} & \textbf{Overall} \\
\midrule
Direct & 65.58 & 48.79 & 58.10 \\
Initial region & 93.83 & 83.15 & 89.08 \\
Corrected region & 94.70 & 86.52 & 91.06 \\
\midrule
\textbf{+ Quality filtering (complete)} & \textbf{96.89} & \textbf{90.57} & \textbf{94.13} \\
\bottomrule
\end{tabular}
\endgroup
\par\vspace{3pt}{\small\raggedright Note: The first three rows use all inputs in each group, counting missing outputs as incorrect. The complete pipeline uses retained annotations in each group.\par}
\par
\end{table}

Initial-region guidance provides the largest incremental gain, and visual correction further improves annotation quality, particularly on Hard samples. Quality filtering increases the accuracy of retained annotations while maintaining 96.10\% coverage.

\begin{figure*}[!t]
\centering
\includegraphics[trim=0bp 9bp 0bp 5bp,clip,width=\linewidth]{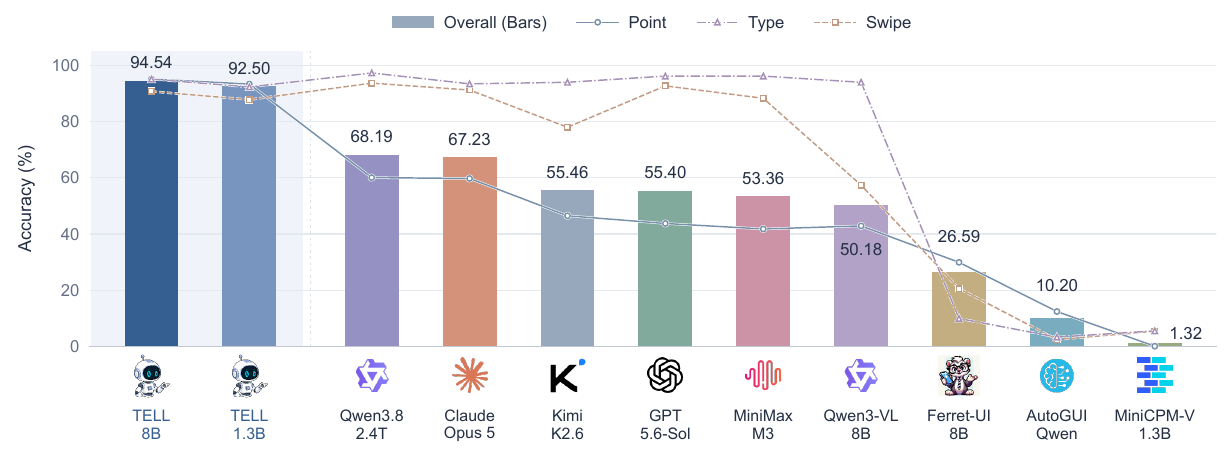}
\caption{Joint semantic accuracy (\%) for single-image action explanation.}
\label{fig:main-results}
\end{figure*}

\subsection{Action explanation and design analysis}\label{sec:4.3}

We first compare single-image explanation performance across models. To understand these results, we examine the role of ActionScope through supervision ablations and bounding box interventions, then compare single- and dual-image input and regions from different sources. These analyses use the 1,666 evaluation actions and their point-action subset. Finally, we test generalization and history dependence on the unseen-application evaluation set. Appendix~\ref{app:C} provides implementation details and complete results, including failure cases and further analyses of region quality, history, and inference cost.

\runinheading{Single-image action explanation} Figure~\ref{fig:main-results} compares joint semantic accuracy, overall and by action type, for general VLMs \citep{anthropic2026claudeopus5,minimax2026m3,moonshotai2026kimik26,openai2026gpt56sol,qwen2026qwen38}, TELL and its original backbones, and AutoGUI \citep{li2025autogui} and Ferret-UI \citep{you2024ferretui} with native prompting interfaces. Qwen3.8-2.4T denotes the Qwen3.8-Max API. All models use one screenshot without external region boxes.

General VLMs are more accurate on typing and swiping than on point actions (Figure~\ref{fig:main-results}). This difference may reflect the greater dependence of point actions on precise alignment between numerical coordinates and specific UI controls. AutoGUI and Ferret-UI also perform poorly on point actions despite having been trained to describe elements specified by points. This suggests that existing element description capabilities do not directly meet the requirements of explaining recorded actions. In contrast, TELL-1.3B and TELL-8B show their main advantage on point actions, suggesting that task-specific training helps models identify the target from action coordinates and generate a corresponding explanation.

\runinheading{ActionScope supervision and use of region information} Table~\ref{tab:3}(a) compares single-image TELL-1.3B and TELL-8B with four versus five output fields. At each model scale, both versions are trained independently from the same GUI-adapted backbone with identical samples, semantic labels, and settings; the four-field version omits only the bounding box field and its supervision. We also intervene on the bounding box field of the five-field models. Before target and purpose generation, we replace this field with a manually annotated box for another UI element on the same screen, then let the model continue generating. Keeping the original screenshot and action parameters, we evaluate whether the continuation still explains the original action correctly and compare its accuracy with original single-image generation (Table~\ref{tab:3}(b)).

\begin{table}[htbp]
\centering\small\setlength{\parskip}{0pt}
\caption{ActionScope supervision and bounding box intervention. Both experiments report joint semantic accuracy (\%). $\Delta$ gives changes in percentage points relative to four-field models in (a) and Original generation in (b).}
\label{tab:3}
\par{\small\centering (a) Models trained with four versus five output fields.\par}\vspace{2pt}
\begingroup
\setlength{\tabcolsep}{3pt}
\begin{tabular}{@{}lcc>{\fontsize{7}{8}\selectfont}rcc>{\fontsize{7}{8}\selectfont}r@{}}
\toprule
\textbf{Subset} & \multicolumn{3}{c}{\textbf{TELL-1.3B}} & \multicolumn{3}{c@{}}{\textbf{TELL-8B}} \\
\cmidrule(lr){2-4}\cmidrule(lr){5-7}
 & \textbf{4 fields} & \textbf{5 fields} & \multicolumn{1}{c}{\boldmath$\Delta$} & \textbf{4 fields} & \textbf{5 fields} & \multicolumn{1}{c@{}}{\boldmath$\Delta$} \\
\midrule
Overall & 88.06 & 92.50 & \textcolor{deltaUp}{\textbf{+4.44}} & 91.60 & 94.54 & \textcolor{deltaUp}{\textbf{+2.94}} \\
\midrule
Point & 88.06 & 93.29 & \textcolor{deltaUp}{\textbf{+5.23}} & 91.73 & 95.08 & \textcolor{deltaUp}{\textbf{+3.35}} \\
Type & 89.50 & 92.27 & \textcolor{deltaUp}{+2.77} & 94.48 & 95.03 & \textcolor{deltaUp}{+0.55} \\
Swipe & 86.76 & 87.75 & \textcolor{deltaUp}{+0.99} & 88.24 & 90.69 & \textcolor{deltaUp}{+2.45} \\
\midrule
Standard & 92.64 & 96.10 & \textcolor{deltaUp}{+3.46} & 96.10 & 97.29 & \textcolor{deltaUp}{+1.19} \\
Hard & 82.35 & 88.01 & \textcolor{deltaUp}{\textbf{+5.66}} & 85.98 & 91.11 & \textcolor{deltaUp}{\textbf{+5.13}} \\
\bottomrule
\end{tabular}
\endgroup
\par\vspace{5pt}
\par{\small\raggedright (b) Generation with the model's predicted box (Original) or an incorrect box (Wrong).\par}\vspace{2pt}
\begingroup
\setlength{\tabcolsep}{3pt}
\begin{tabular}{@{}lcc>{\fontsize{7}{8}\selectfont}rcc>{\fontsize{7}{8}\selectfont}r@{}}
\toprule
\textbf{Action} & \multicolumn{3}{c}{\textbf{TELL-1.3B}} & \multicolumn{3}{c@{}}{\textbf{TELL-8B}} \\
\cmidrule(lr){2-4}\cmidrule(lr){5-7}
 & \textbf{Original} & \textbf{Wrong} & \multicolumn{1}{c}{\boldmath$\Delta$} & \textbf{Original} & \textbf{Wrong} & \multicolumn{1}{c@{}}{\boldmath$\Delta$} \\
\midrule
Point & 93.29 & 60.97 & \textcolor{deltaDown}{\textbf{-32.32}} & 95.08 & 57.46 & \textcolor{deltaDown}{\textbf{-37.62}} \\
Type & 92.27 & 73.48 & \textcolor{deltaDown}{\textbf{-18.79}} & 95.03 & 39.78 & \textcolor{deltaDown}{\textbf{-55.25}} \\
Swipe & 87.75 & 82.35 & \textcolor{deltaDown}{-5.40} & 90.69 & 84.80 & \textcolor{deltaDown}{-5.89} \\
\midrule
Overall & 92.50 & 64.95 & \textcolor{deltaDown}{\textbf{-27.55}} & 94.54 & 58.88 & \textcolor{deltaDown}{\textbf{-35.66}} \\
\bottomrule
\end{tabular}
\endgroup
\par
\end{table}

ActionScope supervision improves joint semantic accuracy at both model scales, with larger gains on point actions and Hard samples (Table~\ref{tab:3}(a)). Accuracy with an incorrect box is markedly lower than with original generation, especially for point actions and typing (Table~\ref{tab:3}(b)), indicating that subsequent descriptions are sensitive to the bounding box field. The smaller gap for swipes may reflect the relatively fixed explanation patterns of routine operations such as page scrolling, which depend less on the specific target identity.

\runinheading{Dual-image input and auxiliary boxes} The single- and dual-image five-field TELL-8B variants use the same GUI-adapted backbone and training settings. The dual-image variant adds post-action screenshots for point actions and swipes and pre-action screenshots for typing, with each pair in chronological order.

\begin{figure}[htbp]
\centering
\includegraphics[trim=0bp 23bp 0bp 0bp,clip,width=\linewidth]{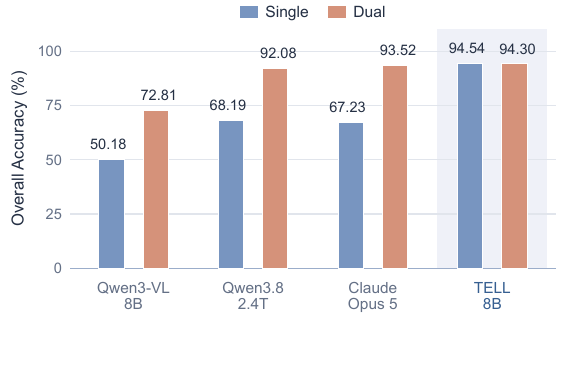}
\caption{Overall joint semantic accuracy (\%) with single- and dual-image input.}
\label{fig:visual-evidence}
\end{figure}

Dual-image input improves overall joint semantic accuracy for the evaluated general VLMs (Figure~\ref{fig:visual-evidence}), suggesting that interface changes provide additional evidence for action explanation. In contrast, TELL-8B achieves similar overall accuracy with single- and dual-image input. Its single-image accuracy also exceeds that of dual-image Qwen3.8-2.4T and Claude Opus 5.

Following prior annotation methods \citep{sun2025osgenesis,lin2025guirewalk}, we provide Qwen3.8-2.4T with dual images and OmniParser boxes. Qwen performs best among general VLMs in our single-image evaluation, and OmniParser is used by GUI-ReWalk. Boxes assist point actions when available; other cases use ordinary dual-image input. This is the best-performing Qwen configuration evaluated, reaching 93.16\% joint semantic accuracy on all 1,666 actions. Single-image TELL-8B achieves a higher accuracy of 94.54\% with fewer visual inputs and lower estimated inference cost, supporting the single-image design.

\runinheading{ActionScope and conventional element boxes} To isolate the effect of the region source, we compare regions from SAM2 \citep{ravi2025sam2}, OmniParser \citep{lu2024omniparser}, and TELL-8B on all 1,281 point actions. We fix the explanation model (Qwen3.8-2.4T), prompts, and evaluation procedure, changing only the region source. When a box is available, the model receives the marked pre-action screenshot and the corresponding crop. Otherwise, it receives the unmarked pre-action screenshot. TELL-8B supplies only predicted boxes, without semantic descriptions. We also measure intersection over union (IoU) between predicted boxes and reference boxes, which were manually annotated for every action and revised through two rounds of review.

\begin{table}[htbp]
\centering\small\setlength{\parskip}{0pt}
\caption{Region availability, localization quality, and action explanation accuracy by region source. Explanation accuracy is Qwen3.8-2.4T's joint semantic accuracy using the supplied regions.}
\label{tab:region-comparison}
\begingroup
\setlength{\tabcolsep}{2.5pt}
\begin{tabular}{@{}lccc@{}}
\toprule
\textbf{Region source} & \textbf{Boxes (\%)} & \textbf{Mean IoU} & \textbf{Qwen acc. (\%)} \\
\midrule
SAM2 & 96.17 & 0.2778 & 80.02 \\
OmniParser & 83.06 & 0.5725 & 84.86 \\
TELL-8B ActionScope & \textbf{100.00} & \textbf{0.7504} & \textbf{94.30} \\
\bottomrule
\end{tabular}
\endgroup
\par\vspace{3pt}{\small\raggedright Note: Box availability and explanation accuracy use all 1,281 actions. Mean IoU uses only samples with a box from the corresponding method.\par}
\par
\end{table}

With Qwen3.8-2.4T fixed, using TELL-8B as the region source yields higher joint semantic accuracy than using SAM2 or OmniParser (Table~\ref{tab:region-comparison}). TELL-8B supplies boxes for every evaluated point action and achieves the highest mean IoU. Its predicted regions thus more closely match the complete action recipients in the manual annotations.

\runinheading{Unseen applications and historical context} We compare three history settings on the unseen-application evaluation set. Reference history provides the previous step's reference descriptions. Recursive history uses each model's own descriptions from the preceding step along the recorded trajectory. No history removes these descriptions. All models use one screenshot.

\begin{table}[htbp]
\centering\small\setlength{\parskip}{0pt}
\caption{Joint semantic accuracy (\%) on unseen applications.}
\label{tab:unseen-history}
\begingroup
\setlength{\tabcolsep}{5pt}
\setlength{\availabletablewidth}{\dimexpr\linewidth-30pt\relax}
\begin{tabular}{@{}>{\raggedright\arraybackslash}p{0.34\availabletablewidth}>{\centering\arraybackslash}p{0.22\availabletablewidth}>{\centering\arraybackslash}p{0.22\availabletablewidth}>{\centering\arraybackslash}p{0.22\availabletablewidth}@{}}
\toprule
\textbf{Model} & \textbf{Reference history} & \textbf{Recursive history} & \textbf{No history} \\
\midrule
TELL-1.3B & 93.69 & 93.47 & 91.55 \\
TELL-8B & \textbf{95.72} & \textbf{95.61} & \textbf{94.14} \\
Qwen3.8-2.4T & 79.05 & 77.70 & 76.80 \\
\bottomrule
\end{tabular}
\endgroup
\end{table}

TELL maintains high accuracy on unseen applications (Table~\ref{tab:unseen-history}). Replacing reference history with recursive history reduces accuracy by less than 0.3 percentage points for both models. Removing history causes a larger decline, showing that history helps explain actions. Without history, both models still exceed 90\% accuracy and outperform Qwen3.8-2.4T under the same condition.

\subsection{Downstream training with TELL annotations}\label{sec:4.4}

After analyzing action explanation and ActionScope (Section~\ref{sec:4.3}), we assess TELL annotations as supervision for GUI navigation and grounding. Single-image TELL-8B generates descriptions, from which a text-based large language model (LLM) reconstructs training instructions. We compare against original dataset instructions, including annotations from humans and large models. Each experiment holds screenshots, action labels, downstream backbones, and training settings fixed. Appendix~\ref{app:D} provides instruction reconstruction and training details, evaluation protocols, and complete downstream results.

\runinheading{Offline GUI navigation} TELL generates screen and action descriptions for 24,352 steps across 1,500 GUIOdyssey trajectories \citep{lu2025guiodyssey}. A text LLM constructs each step's low-level instruction (LLI) from its descriptions and reconstructs each trajectory's task goal from the descriptions and action records across all steps.

Group A retains the original task goals and LLIs. Group B retains the original task goals and reconstructs the LLIs. Group C first reconstructs each task goal, then constructs the LLIs, without access to the original task goal. We fine-tune Qwen3-VL-2B separately on each set.

We evaluate offline using fixed screenshots from 500 randomly sampled trajectories in AndroidControl High \citep{li2024androidcontrol}, containing 2,304 evaluable steps (Table~\ref{tab:4}). With reference LLI history, each step is predicted independently using dataset-provided LLIs from previous steps. Evaluation with generated LLI history starts with an empty history, accumulates LLIs produced by the evaluated model, and stops at the first error or invalid output. With reference history, step accuracy is the percentage of evaluated steps whose predicted action type and applicable arguments are correct under the evaluation protocol.

\begin{table}[htbp]
\centering\small\setlength{\parskip}{0pt}
\caption{Offline GUI navigation on AndroidControl High with different textual supervision.}
\label{tab:4}
\begingroup
\setlength{\tabcolsep}{2.5pt}
\begin{tabular}{@{}lccc@{}}
\toprule
\textbf{Setting} & \textbf{Reference history} & \multicolumn{2}{c@{}}{\textbf{Generated history}} \\
\cmidrule(lr){2-2}\cmidrule(lr){3-4}
 & \textbf{Overall} & \textbf{Correct steps} & \textbf{Traj. acc.} \\
\midrule
Backbone & 17.97 & 59 & 1.60 \\
\midrule
A & 48.26 & 411 & 15.60 \\
B & \textbf{53.43} & \textbf{501} & \textbf{18.40} \\
C & 51.09 & 484 & 17.80 \\
\bottomrule
\end{tabular}
\endgroup
\par\vspace{3pt}{\small\raggedright Note: Correct steps sums correct predictions before the first failure across trajectories. Traj. acc. is the percentage of 500 trajectories with all evaluated actions correct.\par}
\par
\end{table}

Groups B and C outperform Group A under both history settings (Table~\ref{tab:4}), showing that reconstructed step instructions provide effective navigation supervision with either original or reconstructed task goals.

Group C's lower accuracy than Group B may reflect differences in how task goals are expressed during training and evaluation. Goals reconstructed from completed trajectories are more specific and resemble descriptions of the operation steps. In contrast, AndroidControl High mainly states what task to complete, leaving the model to plan the steps. The original task goals retained by Group B may therefore better match the evaluation setting.

\begin{figure}[htbp]
\centering
\includegraphics[width=\linewidth]{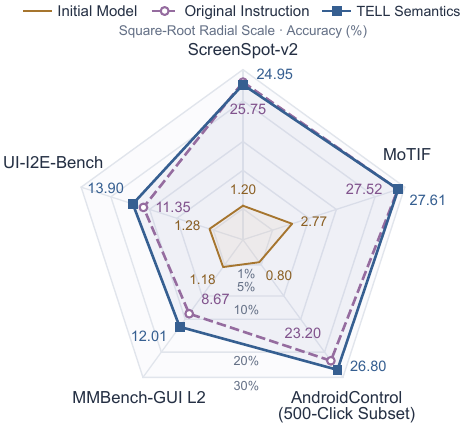}
\caption{GUI grounding accuracy (\%) of SmolVLM2-2.2B.}
\label{fig:grounding}
\end{figure}

\runinheading{GUI grounding} Using approximately 50K samples from AutoGUI \citep{li2025autogui}, Widget Captioning \citep{li2020widget}, and AMEX \citep{chai2025amex}, we compare original grounding instructions with reconstructed instructions. The text LLM reconstructs grounding instructions solely from TELL's target and purpose descriptions, without access to the original instructions or screenshots. For both instruction sets, we fine-tune all language modules of the original SmolVLM2-2.2B backbone \citep{marafioti2025smolvlm}.

We evaluate on ScreenSpot-v2 (mobile) \citep{wu2025osatlas}, MoTIF (click subset) \citep{burns2022motif}, AndroidControl (500-click subset) \citep{li2024androidcontrol}, MMBench-GUI (L2, mobile) \citep{wang2026mmbenchgui}, and UI-I2E-Bench (mobile) \citep{liu2025uie2isynth}. Given a screenshot and an instruction, the model predicts a normalized point, counted as correct if within the reference bounding box.

Training with instructions reconstructed from TELL descriptions yields higher grounding accuracy on several benchmarks (Figure~\ref{fig:grounding}). Together with the navigation results, this shows that TELL annotations provide supervision comparable to or more effective than the original human and large-model annotations. The reconstructed step instructions and trajectory task goals express recorded interactions in natural language, providing a basis for understanding users' operations and tasks.

\section{Conclusion and future work}\label{sec:5}

TELL jointly learns target localization and action explanation from a single screenshot and action evidence through ActionScope supervision. We develop the TELL-Curator annotation pipeline and supporting data resources. Experiments show that ActionScope supervision improves joint semantic accuracy and that bounding box interventions affect subsequent descriptions. TELL predicts regions that better match reference boxes and support action explanation, maintains high accuracy on unseen applications, and provides effective supervision for downstream GUI navigation and grounding. Future work could integrate TELL into interaction logging to expand training data with quality-filtered action descriptions. With user authorization and privacy safeguards, continuous on-device action explanation could provide long-term behavioral records and recent activity context for personalization and proactive assistance.

\clearpage
\flushbottom
\section*{LLM Usage Statement}

We used OpenAI Codex for grammar checking, sentence revision, academic language polishing, literature discovery, LaTeX formatting, and organizing the appendix. The AI models and procedures used for data annotation, verification, evaluation, and downstream training instruction reconstruction are detailed in the main text and appendix. All AI-assisted manuscript content was reviewed by the authors, who take full responsibility for the final manuscript and associated research artifacts.

{\small
\renewcommand{\bibfont}{\spaceskip=\fontdimen2\font plus \fontdimen3\font minus 1.5pt\relax}
\bibliographystyle{ieeenat_fullname}
\bibliography{references}
}
\clearpage
\appendix
\appendixheading{Appendix}
\numberwithin{table}{section}
\renewcommand{\thetable}{\thesection\arabic{table}}
\numberwithin{figure}{section}
\renewcommand{\thefigure}{\thesection\arabic{figure}}

\FloatBarrier
\section{Data and evaluation criteria}\label{app:A}

\subsection{Data sources, coverage, and evaluation splits}\label{app:A.1}

Both GUI domain adaptation and action explanation training exclude samples overlapping with development and evaluation actions, including all their language versions. Appendix~\ref{app:C.1} gives the training configuration.

\noindent\textbf{GUI domain adaptation.} This stage uses 525,653 deduplicated samples covering widget descriptions, GUI grounding, screen descriptions, and screen question answering. Table~\ref{tab:app-A1} lists the direct sources. We use the ScreenQA \citep{hsiao2025screenqa} and Screen2Words \citep{wang2021screen2words} subsets of FineVision and the samples corresponding to AMEX \citep{chai2025amex} images in MP-GUI.

\begin{table}[tb]
\centering\small\setlength{\parskip}{0pt}
\caption{Sources of GUI domain adaptation data.}
\label{tab:app-A1}
\begingroup
\setlength{\tabcolsep}{3pt}
\setlength{\availabletablewidth}{\dimexpr\linewidth-6pt\relax}
\renewcommand{\arraystretch}{1.08}
\begin{tabular}{@{}>{\raggedright\arraybackslash}p{0.7800\availabletablewidth}>{\centering\arraybackslash}p{0.2200\availabletablewidth}@{}}
\toprule
\textbf{Source} & \textbf{Samples} \\
\midrule
GoClick \citep{li2026goclick} & 296,601 \\
FineVision \citep{wiedmann2025finevision} (ScreenQA/Screen2Words) & 84,291 \\
CMGUI \citep{xie2026secagent} & 79,603 \\
MP-GUI \citep{wang2025mpgui} (samples corresponding to AMEX images) & 65,158 \\
\midrule
Total & 525,653 \\
\bottomrule
\end{tabular}
\endgroup
\par
\end{table}

\noindent\textbf{Action explanation training set.} We use screenshots and action records from CMGUI \citep{xie2026secagent}, GUI-Libra \citep{yang2026guilibra}, LearnGUI \citep{liu2026learnact}, OpenMobile \citep{cheng2026openmobile}, AitZ \citep{zhang2024aitz}, AndroidLens \citep{cao2025androidlens}, OS-Genesis \citep{sun2025osgenesis}, Mobile-R1 \citep{gu2026mobiler1}, and OS-Nav \citep{zhang2026omegause} as source data. TELL-Curator adds ActionScope regions and semantic annotations to construct our action explanation training set.

The training set contains 196,761 unique action events and 298,503 records, including 189,892 in English and 108,611 in Chinese (Table~\ref{tab:app-A3}). Chinese and English responses for the same action count as separate records. A model translates responses with the screenshot as context, preserving UI text in its original language to keep target names consistent.

Humans annotate 4,791 actions for which automatic annotation fails or is rejected by filtering. Of 1,000 records randomly audited from the final training set in proportion to action type, 98.3\% have correct regions and semantics (Section~\ref{sec:4.1}).

\begin{table}[tb]
\centering\small\setlength{\parskip}{0pt}
\caption{Action distribution in the action explanation training set.}
\label{tab:app-A3}
\begingroup
\setlength{\tabcolsep}{3pt}
\setlength{\availabletablewidth}{\dimexpr\linewidth-12pt\relax}
\renewcommand{\arraystretch}{1.08}
\begin{tabular}{@{}>{\raggedright\arraybackslash}p{0.4200\availabletablewidth}>{\centering\arraybackslash}p{0.2800\availabletablewidth}>{\centering\arraybackslash}p{0.3000\availabletablewidth}@{}}
\toprule
\textbf{Action} & \textbf{Unique actions} & \textbf{Annotation records} \\
\midrule
Point & 165,685 & 259,033 \\
Swipe & 13,640 & 22,034 \\
Type & 17,436 & 17,436 \\
\midrule
Total & 196,761 & 298,503 \\
\bottomrule
\end{tabular}
\endgroup
\par
\end{table}

Point includes 164,943 clicks with 258,135 records and 742 long presses with 898 records.

\noindent\textbf{Development and evaluation sets.} We select actions covering diverse applications, action types, and targets, with a nearly 1:1 ratio of Standard to Hard samples. The development and evaluation sets are disjoint (Table~\ref{tab:app-A4}). The development set supports iterative refinement of TELL-Curator's annotation procedure, prompts, and filtering rules, as well as ablation analysis. The evaluation set measures Curator's annotation quality and the performance of action explanation models. Humans inspect every region and semantic annotation in both sets and correct errors to produce the reference annotations.

\begin{table}[tbp]
\centering\small\setlength{\parskip}{0pt}
\caption{Development and evaluation set sizes and composition.}
\label{tab:app-A4}
\begingroup
\setlength{\tabcolsep}{3pt}
\setlength{\availabletablewidth}{\dimexpr\linewidth-18pt\relax}
\renewcommand{\arraystretch}{1.08}
\begin{tabular}{@{}>{\raggedright\arraybackslash}p{0.2500\availabletablewidth}>{\centering\arraybackslash}p{0.2500\availabletablewidth}>{\centering\arraybackslash}p{0.2500\availabletablewidth}>{\centering\arraybackslash}p{0.2500\availabletablewidth}@{}}
\toprule
\textbf{Measure} & \textbf{Development} & \textbf{Evaluation} & \textbf{Combined} \\
\midrule
Actions & 500 & 1,666 & 2,166 \\
Standard & 215 & 924 & 1,139 \\
Hard & 285 & 742 & 1,027 \\
English & 336 & 995 & 1,331 \\
Chinese & 164 & 671 & 835 \\
\bottomrule
\end{tabular}
\endgroup
\par
\end{table}

The development set contains 460 Point, 21 Type, and 19 Swipe samples. The evaluation set contains 1,281, 181, and 204, respectively, and covers at least 221 identified applications. Clicks and long presses are combined as Point, with accuracy computed from their pooled correct counts.

\noindent\textbf{Difficulty assignment.} Annotators assign difficulty while selecting the reference annotations, using the following criteria.

\begin{enumerate}
\item Spatial identification: small, low-contrast, occluded, or cropped targets, or localization among densely arranged controls.
\item Recipient extent: distinguishing a parent container from an independent child control, such as a card and a button within it.
\item Entity correspondence: distinguishing repeated targets through their row, column, time, price, or other attributes.
\item UI layers: identifying the recipient among dialogs, overlays, masks, and background content.
\item Local swipes: identifying picker wheels, sliders, carousels, and nested scrolling regions.
\item Text entry and state: competing input fields, unclear focus, or subtle state differences that change an action's meaning.
\item Functional cues: interpreting similar graphics or functions when explicit labels are absent.
\end{enumerate}

Each factor is rated 0, 1, or 2 for no, mild, or clear difficulty, taking the highest rating within each category. A sample is Hard if any category scores 2 or at least two categories score 1; all others are Standard. Annotators ground these ratings in the visible cues of each selected sample.

\noindent\textbf{Unseen application evaluation set.} We randomly sample trajectories from AndroidControl to construct an evaluation set covering 110 applications absent from TELL's training data. The set contains 888 scored actions from 359 complete trajectories and is reported separately from the 1,666-action main evaluation set. Appendix~\ref{app:C.7} details the history settings and results.

\subsection{Semantic correctness}\label{app:A.2}

\begin{figure*}[tbp]
\centering
\includegraphics[width=\linewidth]{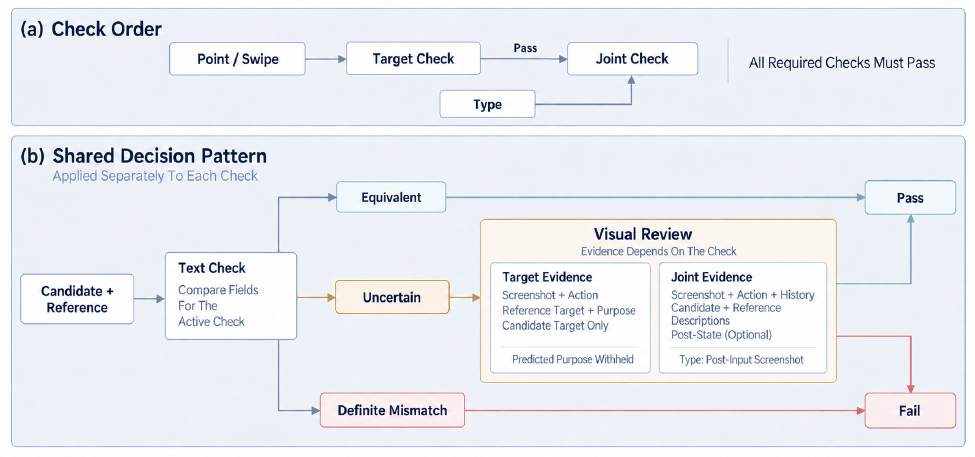}
\caption{Semantic evaluation. Each check uses text comparison followed by visual review of uncertain cases. Type uses joint assessment only.}
\label{fig:app-semantic-evaluation}
\end{figure*}

Annotation and model evaluations use the same criteria (Figure~\ref{fig:app-semantic-evaluation}). Point and Swipe pass if both independent target verification and joint semantic assessment pass. Type undergoes joint semantic assessment only. Screen descriptions and bounding box quality are excluded from semantic scores.

\noindent\textbf{Independent target verification.} A text model compares \nolinkurl{action_ui_target} with the reference target. Equivalent names pass, descriptions that clearly identify another object fail, and uncertain cases proceed to visual review. The visual model receives the action screenshot, normalized action parameters, the reference target and purpose, and the predicted target. A hollow point marker or swipe trajectory indicates the action location. To assess the target field independently, visual review excludes the predicted purpose, history, post-action screenshot, and generated box. For Swipe, the target is the receiving container.

\noindent\textbf{Joint semantic assessment.} The target and purpose are compared jointly with the reference, allowing equivalent wording and complementary information across fields. Semantically equivalent responses pass; definite contradictions in function, state, direction, or entered text fail. A visual model reviews the remaining cases using the screenshot, action, previous-step history, and both predicted and reference descriptions, with a post-action screenshot when needed. Type uses the screenshot after text entry.

Both text checks use DeepSeek-v4-flash-0731 \citep{deepseekai2026deepseekv4}. Visual target verification and visual review for joint semantic assessment both use Qwen3.7-122B-A10B \citep{qwen2026qwen37plus}. Model and annotation evaluations use the same configuration, with thinking mode disabled throughout. Appendix~\ref{app:F.6} provides prompt excerpts.

Model evaluation and development experiments without quality filtering compute joint semantic accuracy over all inputs, counting generation failures as incorrect. After quality filtering, accuracy is computed over automatically retained annotations. We also report coverage, the fraction of all inputs whose annotations are retained (Appendices~\ref{app:B.4} and~\ref{app:B.5}).

\subsection{Evaluation reliability}\label{app:A.3}

We draw a stratified random sample of 100 actions from the 1,666-sample evaluation set, stratifying by action type and difficulty. Responses from three models yield 300 responses across these 100 action scenarios. Humans assess each response using the screenshot, action, and context, and we compare their decisions with the evaluation judge. Table~\ref{tab:app-A5} reports 100 responses per model.

\begin{table}[tb]
\centering\small\setlength{\parskip}{0pt}
\caption{Agreement between the judge and human assessment.}
\label{tab:app-A5}
\begingroup
\setlength{\tabcolsep}{3pt}
\setlength{\availabletablewidth}{\dimexpr\linewidth-18pt\relax}
\renewcommand{\arraystretch}{1.08}
\begin{tabular}{@{}>{\raggedright\arraybackslash}p{0.4300\availabletablewidth}>{\centering\arraybackslash}p{0.2100\availabletablewidth}>{\centering\arraybackslash}p{0.1800\availabletablewidth}>{\centering\arraybackslash}p{0.1800\availabletablewidth}@{}}
\toprule
\textbf{Model} & \textbf{Agreement (\%)} & \textbf{False accepts} & \textbf{False rejects} \\
\midrule
TELL-8B, single image & 100.00 & 0 & 0 \\
Qwen3.8-2.4T, single image & 99.00 & 1 & 0 \\
MiniMax M3 & 99.00 & 1 & 0 \\
\midrule
Total & 99.33 & 2 & 0 \\
\bottomrule
\end{tabular}
\endgroup
\par
\end{table}

Both disagreements are false accepts. One confuses neighboring activities, and the other assigns a favorite button to the wrong item.

\noindent\textbf{Replacing the visual judge.} To test for possible bias from Qwen models participating in annotation, verification, and visual evaluation, we replace the Qwen visual models in both checks with MiniMax M3. M3 does not participate in data annotation or verification. We reevaluate all 11 models on the same 1,666 actions, keeping the reference annotations, evaluated responses, text judgments, and all other evaluation settings unchanged.

\begin{table}[tb]
\centering\small\setlength{\parskip}{0pt}
\caption{Overall joint semantic accuracy before and after replacing the visual judge. Changes are in percentage points.}
\label{tab:app-judge-swap}
\begingroup
\setlength{\tabcolsep}{3pt}
\setlength{\availabletablewidth}{\dimexpr\linewidth-18pt\relax}
\renewcommand{\arraystretch}{1.08}
\begin{tabular}{@{}>{\raggedright\arraybackslash}p{0.3700\availabletablewidth}>{\centering\arraybackslash}p{0.2300\availabletablewidth}>{\centering\arraybackslash}p{0.2200\availabletablewidth}>{\centering\arraybackslash}p{0.1800\availabletablewidth}@{}}
\toprule
\textbf{Model} & \textbf{Original judge (\%)} & \textbf{M3 judge (\%)} & \textbf{Change} \\
\midrule
Qwen3.8-2.4T & 68.19 & 68.01 & $-0.18$ \\
Claude Opus 5 & 67.23 & 67.29 & $+0.06$ \\
GPT-5.6-Sol & 55.40 & 55.40 & 0.00 \\
MiniMax M3 & 53.36 & 53.24 & $-0.12$ \\
Kimi K2.6 & 55.46 & 55.64 & $+0.18$ \\
AutoGUI-Qwen & 10.20 & 10.56 & $+0.36$ \\
Ferret-UI-8B & 26.59 & 26.83 & $+0.24$ \\
MiniCPM-V-1.3B & 1.32 & 1.44 & $+0.12$ \\
Qwen3-VL-8B & 50.18 & 49.82 & $-0.36$ \\
TELL-1.3B & 92.50 & 92.08 & $-0.42$ \\
TELL-8B & 94.54 & 94.12 & $-0.42$ \\
\bottomrule
\end{tabular}
\endgroup
\par
\end{table}

Overall joint semantic accuracy changes by at most 0.42 percentage points for every model. The ranking is unchanged, with TELL-8B and TELL-1.3B remaining first and second.

\section{Annotation design and quality control}\label{app:B}

\subsection{Region annotation and visual inputs}\label{app:B.1}

Localization and semantic annotation use Qwen3.5-35B-A3B. All API calls use temperature=0 with thinking mode disabled.

\noindent\textbf{Stages 1--2: Region localization and correction.} Stage 1 proposes an initial box. Stage 2 displays its blue box on the main screenshot and checks both the recipient and its full extent. Both stages show hollow locator markers for Point. For Type and Swipe, Stage 2 receives views of the same screenshot with and without the initial box. Type localization uses the screenshot after text entry, the actual entered text, and previous-step history.

In layered interfaces, the region follows the object the action actually reaches. The recipient may be a foreground control, background outside a dialog that dismisses it, or a control beneath a non-blocking overlay. After retries, a structurally valid initial box proceeds to Stage 2 even if it excludes the action point. If no valid initial box can be generated, or the final box fails validation, the sample goes to manual review; the pipeline does not fall back to the initial box.

\noindent\textbf{Stage 3: Separate screen and action annotation.} The screen pass uses an unmarked full screenshot, and the action pass marks the final region on the same screenshot (Table~\ref{tab:app-B1}). Both passes receive the action and previous-step history, and the action pass also receives region coordinates.

\begin{table}[tbp]
\centering\small\setlength{\parskip}{0pt}
\caption{Visual inputs for Stage 3. Both passes use the same full screenshot. The screen pass is unmarked; the action pass marks the final region and includes a crop where indicated.}
\label{tab:app-B1}
\begingroup
\setlength{\tabcolsep}{3pt}
\setlength{\availabletablewidth}{\dimexpr\linewidth-12pt\relax}
\renewcommand{\arraystretch}{1.08}
\begin{tabular}{@{}>{\raggedright\arraybackslash}p{0.1700\availabletablewidth}>{\raggedright\arraybackslash}p{0.3300\availabletablewidth}>{\raggedright\arraybackslash}p{0.5000\availabletablewidth}@{}}
\toprule
\textbf{Action} & \textbf{Screen pass} & \textbf{Action pass} \\
\midrule
Point & Pre-action & Region + crop \\
Type & Post-input & Input region \\
Swipe & Pre-action & Receiving container + crop \\
\bottomrule
\end{tabular}
\endgroup
\par
\end{table}

Stage 3 receives numerical action coordinates without point markers or swipe trajectories. Point and Swipe use enlarged region crops that retain the region boundary and may also receive reliable post-action screenshots.

\noindent\textbf{Annotation assembly.} The two outputs and the final Stage 2 box form the five-field annotation. For Type, the purpose field is populated programmatically with the original logged text, preserving every character. Logged text is used to construct labels but is withheld from TELL during evaluation (Appendix~\ref{app:C.2}). Swipe direction is computed from the start and end points and expressed consistently. Unresolved invalid or marker-contaminated outputs go to humans for completion or correction. Appendices~\ref{app:F.2} and~\ref{app:F.3} provide the localization and semantic annotation prompts.

\subsection{Risk-driven quality filtering}\label{app:B.2}

\noindent\textbf{Rule-based validation.} We check output completeness and validity, including a valid box containing the action point for Point or the start point for Swipe. A swipe endpoint may fall outside the region. Any failure triggers manual review.

\noindent\textbf{Semantic risk.} Type actions directly reuse the entered text from the original record and bypass semantic risk screening and annotation verification. For Point samples passing rule-based validation, we concatenate the target and purpose and provide them to POINTS-GUI-G with the unmarked main screenshot. POINTS-GUI-G returns coordinates in $[0,1]$. We multiply valid point coordinates by 1,000 to convert them to ActionScope's $[0,1000]$ coordinate system before checking whether the point lies within the final region. Swipe risk is determined from the localization process and container type. Samples meeting any applicable condition in Table~\ref{tab:app-B2} are checked by the annotation verifier (Verifier); the rest are retained automatically. Appendix~\ref{app:F.4} provides the reverse grounding prompt.

\begin{table*}[tbp]
\centering\small\setlength{\parskip}{0pt}
\caption{Conditions that trigger the Verifier after rule-based validation.}
\label{tab:app-B2}
\begingroup
\setlength{\tabcolsep}{3pt}
\setlength{\availabletablewidth}{\dimexpr\linewidth-12pt\relax}
\renewcommand{\arraystretch}{1.08}
\begin{tabular}{@{}>{\raggedright\arraybackslash}p{0.1000\availabletablewidth}>{\raggedright\arraybackslash}p{0.2300\availabletablewidth}>{\raggedright\arraybackslash}p{0.6700\availabletablewidth}@{}}
\toprule
\textbf{Action} & \textbf{Risk source} & \textbf{Trigger} \\
\midrule
Point & Reverse grounding & The predicted point lies outside the box, or no valid grounding result is obtained. \\
Swipe & Unstable localization & Localization requires retries or lacks a valid stage result. \\
Swipe & Region change & The region box, container type, or recipient category changes between stages. \\
Swipe & Uncertain judgment & The judgment or recipient category is uncertain, or confidence is low (below 0.8 or explicitly flagged). \\
Swipe & Recipient ambiguity & The recipient is an ambiguous local control, such as a picker or slider, or an unclassified swipe region. \\
\bottomrule
\end{tabular}
\endgroup
\par
\end{table*}

Region changes are checked without IoU. Ordinary page or list scrolling is retained automatically when localization succeeds on the first attempt, the region is clear, and the two stages agree. A large region or a foreground/background relationship alone does not trigger risk.

\noindent\textbf{Two-pass verification.} The Verifier uses Qwen3.5-122B-A10B. It first identifies the recipient and its function from the main screenshot with action markers, action parameters, and previous-step history, consulting the post-action screenshot as needed. It then uses this assessment, the candidate annotation, the full screenshot, and the region crop to decide whether to retain the annotation. Passing samples retain their original labels. Failed cases and cases without a valid judgment after retries go to manual review. Appendix~\ref{app:F.4} gives the verification prompts.

\subsection{Pipeline and visual evidence ablations}\label{app:B.3}

We compare the effects of action location visualization, region correction, region crops, and quality filtering on 500 development actions (Table~\ref{tab:app-B3}). Model settings follow Appendix~\ref{app:B.1}, and semantic evaluation follows Appendix~\ref{app:A.2}.

M0 generates the five fields directly. M1 and M2 use the initial Stage 1 region and the corrected Stage 2 region, respectively, for annotation. The complete pipeline adds Stage 4 quality filtering to M2. Section~\ref{sec:4.2} describes these pipeline settings.

E1 visualizes the action location without a region box or crop. M1, E2, and M2 draw region boxes during action annotation without action location markers. E2 and M2 use the same corrected boxes, with crops added only in M2. Crops apply only to Point and Swipe. For Type, the region-guided settings use the full post-input screenshot with the region box drawn.

\begin{table}[tb]
\centering\small\setlength{\parskip}{0pt}
\caption{Pipeline and visual evidence ablations on the 500-sample development set.}
\label{tab:app-B3}
\begingroup
\setlength{\tabcolsep}{3pt}
\setlength{\availabletablewidth}{\dimexpr\linewidth-12pt\relax}
\renewcommand{\arraystretch}{1.08}
\begin{tabular}{@{}>{\raggedright\arraybackslash}p{0.5700\availabletablewidth}>{\centering\arraybackslash}p{0.2200\availabletablewidth}>{\centering\arraybackslash}p{0.2100\availabletablewidth}@{}}
\toprule
\textbf{Setting} & \textbf{Correct/}\newline\textbf{samples} & \textbf{Joint semantic acc. (\%)} \\
\midrule
M0: numerical action parameters, direct five-field generation & 259/500 & 51.80 \\
E1: action location marker, no region box or crop & 415/500 & 83.00 \\
M1: full screenshot with initial region box + crop & 450/500 & 90.00 \\
E2: full screenshot with corrected region box & 446/500 & 89.20 \\
M2: full screenshot with corrected region box + crop & 479/500 & 95.80 \\
\midrule
\textbf{Complete: M2 + quality filtering} & \textbf{477/487} & \textbf{97.95} \\
\bottomrule
\end{tabular}
\endgroup
\par\vspace{3pt}
{\footnotesize\raggedright The first five rows are scored before quality filtering on all 500 inputs, with generation failures counted as incorrect. The complete pipeline is scored on 487 automatically retained annotations, with 13 samples referred for manual review.\par}
\par
\end{table}

Visualizing the action location increases accuracy from 51.80\% to 83.00\%. With region crops retained, visual correction further improves accuracy from 90.00\% to 95.80\%. With the corrected boxes fixed, adding crops yields a gain of 6.60 percentage points.

\subsection{Quality filtering ablations}\label{app:B.4}

On the same 500 development samples, we examine retention and referral of M2 annotations. Accuracy after filtering uses retained samples as its denominator, and coverage uses all 500 inputs. These results exclude subsequent human correction of referred samples.

\noindent\textbf{Filtering and manual review burden.} Table~\ref{tab:app-B4} fixes M2's annotations and evaluation results while comparing filtering settings. Failures of rule-based validation go directly to manual review. Reverse grounding and swipe risks follow Appendix~\ref{app:B.2}. The direct referral settings send flagged samples to humans. The complete pipeline first checks these risk samples with the Verifier, retaining annotations that pass and referring the rest.

The Verifier checks 36 risk samples and retains 28, including 27 correct annotations and one incorrect annotation.

\begin{table}[tbp]
\centering\small\setlength{\parskip}{0pt}
\caption{Quality filtering of M2 annotations on the 500-sample development set.}
\label{tab:app-B4}

\begingroup
\setlength{\tabcolsep}{2pt}
\setlength{\availabletablewidth}{\dimexpr\linewidth-20pt\relax}
\renewcommand{\arraystretch}{1.08}
\begin{tabular}{@{}>{\raggedright\arraybackslash}p{0.2600\availabletablewidth}>{\centering\arraybackslash}p{0.2100\availabletablewidth}>{\centering\arraybackslash}p{0.1000\availabletablewidth}>{\centering\arraybackslash}p{0.1000\availabletablewidth}>{\centering\arraybackslash}p{0.1600\availabletablewidth}>{\centering\arraybackslash}p{0.1700\availabletablewidth}@{}}
\toprule
\textbf{Setting} & \textbf{Correct/}\newline\textbf{total} & \textbf{Err.} & \textbf{Miss.} & \textbf{Acc. (\%)} & \textbf{Review (n)} \\
\midrule
Unfiltered & 479/500 & 16 & 5 & 95.80 & 0 \\
Rules & 479/495 & 16 & 0 & 96.77 & 5 \\
+ Grounding risk & 460/470 & 10 & 0 & 97.87 & 30 \\
+ Swipe risk & 450/459 & 9 & 0 & 98.04 & 41 \\
Complete & 477/487 & 10 & 0 & 97.95 & 13 \\
\bottomrule
\end{tabular}
\endgroup

\par\vspace{3pt}
{\footnotesize\raggedright The first row uses all inputs as the denominator; subsequent rows use retained samples. Err. and Miss. count incorrect and missing outputs, respectively; both count as errors.\par}
\par
\end{table}

\subsection{Complete Curator results on the evaluation set}\label{app:B.5}

Table~\ref{tab:app-B5} supplements main-text Table~\ref{tab:2} with annotation retention and manual review counts for all 1,666 evaluation actions. Models and filtering rules follow Section~\ref{sec:4.2} and Appendix~\ref{app:B.2}. All results are measured before human correction or completion of pipeline outputs.

\begin{table}[tb]
\centering\small\setlength{\parskip}{0pt}
\caption{Annotation retention and quality of TELL-Curator on the evaluation set.}
\label{tab:app-B5}
\begingroup
\setlength{\tabcolsep}{3pt}
\setlength{\availabletablewidth}{\dimexpr\linewidth-18pt\relax}
\renewcommand{\arraystretch}{1.08}
\begin{tabular}{@{}>{\raggedright\arraybackslash}p{0.4900\availabletablewidth}>{\centering\arraybackslash}p{0.1700\availabletablewidth}>{\centering\arraybackslash}p{0.1700\availabletablewidth}>{\centering\arraybackslash}p{0.1700\availabletablewidth}@{}}
\toprule
\textbf{Measure} & \textbf{Standard} & \textbf{Hard} & \textbf{Total} \\
\midrule
Inputs & 924 & 742 & 1,666 \\
Generated annotations & 915 & 730 & 1,645 \\
Filtered annotations & 14 & 30 & 44 \\
Automatically retained & 901 & 700 & 1,601 \\
Referred to humans & 23 & 42 & 65 \\
Retained accuracy (\%) & 96.89 & 90.57 & 94.13 \\
Coverage (\%) & 97.51 & 94.34 & 96.10 \\
\bottomrule
\end{tabular}
\endgroup
\par\vspace{3pt}
{\footnotesize\raggedright Retained accuracy uses automatically retained samples as the denominator; coverage uses all inputs. Referrals include samples without generated annotations and those rejected by filtering.\par}
\par
\end{table}

Quality filtering raises accuracy among generated annotations from 92.22\% to 94.13\%.

\section{TELL training and model analysis}\label{app:C}

\subsection{Models and training configuration}\label{app:C.1}

TELL-1.3B uses MiniCPM-V-4.6-1.3B with its 16x visual token compression, and TELL-8B uses Qwen3-VL-8B-Instruct. Both retain their original visual modules.

For each model, we merge the adapter weights after adaptation on public GUI data, then initialize a new adapter for fine-tuning on the shared action explanation training set. Appendix~\ref{app:A.1} describes the data, and Table~\ref{tab:app-C1} gives both stages' configurations.

Of the 298,503 action explanation training records, 76,785 (25.72\%) have no previous-step history, and 6,778 (2.27\%) use deliberately mismatched history. Both retain the current action's region and semantic labels, training the model to rely primarily on the current screenshot and action parameters.

Both stages use AdamW, LoRA dropout of 0.05, and 3\% warmup, with the remaining settings in Table~\ref{tab:app-C1}. We merge the final adapter from each stage without selecting checkpoints by test performance. Weight decay is 0.01 during action explanation fine-tuning.

\begin{table}[tbp]
\centering\small\setlength{\parskip}{0pt}
\caption{TELL training configuration. The TELL columns specify action explanation fine-tuning. Both stages use cosine learning rate (LR) decay.}
\label{tab:app-C1}
\begingroup
\setlength{\tabcolsep}{3pt}
\setlength{\availabletablewidth}{\dimexpr\linewidth-18pt\relax}
\renewcommand{\arraystretch}{1.08}
\begin{tabular}{@{}>{\raggedright\arraybackslash}p{0.3100\availabletablewidth}>{\centering\arraybackslash}p{0.2100\availabletablewidth}>{\centering\arraybackslash}p{0.2400\availabletablewidth}>{\centering\arraybackslash}p{0.2400\availabletablewidth}@{}}
\toprule
\textbf{Setting} & \textbf{GUI adapt.} & \textbf{TELL-1.3B} & \textbf{TELL-8B} \\
\midrule
Records & 525,653 & 298,503 & 298,503 \\
LoRA rank / alpha & 32 / 64 & 128 / 256 & 128 / 256 \\
Epochs & 1 & 1 & 1 \\
Effective batch & 32 & 48 & 48 \\
Peak LR & $5\times10^{-5}$ & $3\times10^{-5}$ & $2\times10^{-5}$ \\
Min. LR & $1\times10^{-5}$ & $1\times10^{-5}$ & $5\times10^{-6}$ \\
\bottomrule
\end{tabular}
\endgroup
\par
\end{table}

LoRA covers the attention and feed-forward linear modules in all language layers. The visual modules and original backbone parameters remain frozen. Training minimizes autoregressive cross-entropy on answer tokens only.

Each training example combines a screen description request with one action explanation request (Appendix~\ref{app:F.1}). In a single autoregressive generation, the model outputs five fields in order: \nolinkurl{current_page}, \nolinkurl{action_relevant_screen_info}, \nolinkurl{action_ui_bbox}, \nolinkurl{action_ui_target}, and \nolinkurl{action_purpose}.

Within each comparison of output fields or screenshot inputs, variants are trained independently from the same GUI-adapted backbone with newly initialized rank-128 adapters. Training examples, semantic labels, and settings are identical within each comparison. For each backbone, the four-field variant removes only the bounding box field and its supervision. The single-image and dual-image five-field TELL-8B variants differ only in visual input, following the screenshot protocol in Appendix~\ref{app:C.2}.

\subsection{Evaluation inputs and baseline adaptation}\label{app:C.2}

In the 1,666-action evaluation, each action is evaluated independently using the recorded action, its screenshots, and the dataset-provided screen and action descriptions from the immediately preceding step. This one-step textual history does not accumulate earlier model predictions. Appendix~\ref{app:C.7} describes the history settings for the unseen-application evaluation.

\begin{itemize}
\item Single-image input uses the pre-action screenshot for Point (clicks and long presses) and Swipe, and the post-action screenshot for Type.
\item Dual-image input adds the other screenshot, with both images ordered before then after the action.
\end{itemize}

For Type, the logged input string is withheld. The model identifies the receiving field and reads the visible text from the post-action screenshot. Preceding history is provided as context when available. Ordinary single-image and dual-image configurations provide no external bounding boxes. General VLMs generate five-field action descriptions in both configurations, using the prompts in Appendix~\ref{app:F.5}.

Qwen3.8-2.4T denotes the Qwen3.8-Max API, and Qwen3.5-122B denotes Qwen3.5-122B-A10B. The untuned backbones are MiniCPM-V-4.6-1.3B and Qwen3-VL-8B-Instruct. AutoGUI-Qwen-v0.1 and Ferret-UI Llama8B-anyres use their native question interfaces, adapted to Type and Swipe actions. Their free-text answers are evaluated for the semantics they express without requiring the five-field format. Untuned MiniCPM receives the generic five-field prompt, with generation and parsing failures counted as incorrect under the shared rules.

The external region experiments comprise two comparisons. Appendix~\ref{app:C.4} evaluates Qwen3.8-2.4T with dual-image input and parser-generated regions, supplying Point actions with SAM2 or OmniParser boxes generated according to Table~\ref{tab:app-C2}. Appendix~\ref{app:C.6} holds the Qwen explanation model, prompts, and pre-action screenshot fixed while comparing regions from SAM2, OmniParser, and TELL-8B.

\begin{table}[tbp]
\centering\small\setlength{\parskip}{0pt}
\caption{External region cue configurations.}
\label{tab:app-C2}
\begingroup
\setlength{\tabcolsep}{3pt}
\setlength{\availabletablewidth}{\dimexpr\linewidth-12pt\relax}
\renewcommand{\arraystretch}{1.08}
\begin{tabular}{@{}>{\raggedright\arraybackslash}p{0.2000\availabletablewidth}>{\raggedright\arraybackslash}p{0.3700\availabletablewidth}>{\raggedright\arraybackslash}p{0.4300\availabletablewidth}@{}}
\toprule
\textbf{Setting} & \textbf{SAM2} & \textbf{OmniParser} \\
\midrule
Version & SAM2 Hiera-L & OmniParser V2 \\
Regions & Masks from a positive action-point prompt & Full-image detection and OCR \\
Box choice & Tight box of the highest-scoring mask & Smallest candidate box containing the action point; no interactivity filter \\
\bottomrule
\end{tabular}
\endgroup
\par
\end{table}

In the dual-image configuration with region assistance, prediction falls back to ordinary dual-image input if no valid box contains the action point.

With a valid box, the model receives the full pre-action screenshot with a red box, an unmarked crop of that box, and the full post-action screenshot. The 181 Type and 204 Swipe predictions are reused from the ordinary dual-image configuration, so the direct region cue comparison concerns Point actions. Region cue configurations use a four-field region description prompt, whereas ordinary dual-image prediction uses a five-field prompt. The comparison therefore evaluates the combined input and prompt configuration.

\begin{table*}[tbp]
\centering\small\setlength{\parskip}{0pt}
\caption{Joint semantic accuracy (\%) for action explanation from a single screenshot.}
\label{tab:A1}\label{tab:app-C3}
\begingroup
\small
\setlength{\tabcolsep}{3pt}
\setlength{\availabletablewidth}{\dimexpr\linewidth-36pt\relax}
\begin{tabular}{@{}>{\raggedright\arraybackslash}p{0.3800\availabletablewidth}>{\centering\arraybackslash}p{0.1000\availabletablewidth}>{\centering\arraybackslash}p{0.1000\availabletablewidth}>{\centering\arraybackslash}p{0.1000\availabletablewidth}>{\centering\arraybackslash}p{0.1000\availabletablewidth}>{\centering\arraybackslash}p{0.1150\availabletablewidth}>{\centering\arraybackslash}p{0.1050\availabletablewidth}@{}}
\toprule
\textbf{Model} & \textbf{Overall} & \textbf{Point} & \textbf{Type} & \textbf{Swipe} & \textbf{Standard} & \textbf{Hard} \\
\cmidrule(lr){1-1}\cmidrule(lr){2-2}\cmidrule(lr){3-5}\cmidrule(lr){6-7}
Qwen3.8-2.4T & 68.19 & 60.03 & \textbf{97.24} & \textbf{93.63} & 77.16 & 57.01 \\
Claude Opus 5 & 67.23 & 59.72 & 93.37 & 91.18 & 75.32 & 57.14 \\
GPT-5.6-Sol & 55.40 & 43.72 & 96.13 & 92.65 & 64.72 & 43.80 \\
MiniMax M3 & 53.36 & 41.76 & 96.13 & 88.24 & 61.15 & 43.67 \\
Kimi K2.6 & 55.46 & 46.45 & 93.92 & 77.94 & 64.07 & 44.74 \\
\midrule
AutoGUI-Qwen & 10.20 & 12.41 & 3.31 & 2.45 & 9.52 & 11.05 \\
Ferret-UI-8B & 26.59 & 29.90 & 9.94 & 20.59 & 28.35 & 24.39 \\
\midrule
MiniCPM-V-1.3B & 1.32 & 0.08 & 5.52 & 5.39 & 1.73 & 0.81 \\
Qwen3-VL-8B & 50.18 & 42.86 & 93.92 & 57.35 & 58.98 & 39.22 \\
\midrule
\textbf{TELL-1.3B} & 92.50 & 93.29 & 92.27 & 87.75 & 96.10 & 88.01 \\
\textbf{TELL-8B} & \textbf{94.54} & \textbf{95.08} & 95.03 & 90.69 & \textbf{97.29} & \textbf{91.11} \\
\bottomrule
\end{tabular}
\endgroup
\par
\end{table*}

\subsection{Bounding box intervention}\label{app:C.3}

We replace the generated bounding box field to test its effect on subsequent target and purpose descriptions. The model first generates the screen fields and bounding box. We then replace \nolinkurl{action_ui_bbox} in the continuation prefix with an incorrect box, preserving the screenshot, action coordinates, questions, preceding history, and each model's own generated screen fields. The incorrect box is not drawn on the image, and no target or purpose answer is supplied. Continuation uses no cached state containing the original box. The model then continues generating the target and purpose, which are scored against the original action.

We manually select a different visible receiver with its own semantics on the same screen. For Point, the incorrect box excludes the action point. For Type, we preferentially select another input field. For Swipe, we select a region with a different functional recipient, excluding subregions of the original scrolling container. Coordinates are normalized to 0--1000. Regions are distinguished by their functional recipients, without an IoU criterion.

Under the incorrect-box condition, TELL-1.3B and TELL-8B correctly explain 1,082 and 981 of the 1,666 actions, respectively. Main-text Table~\ref{tab:3}(b) compares these results with original generation.

\subsection{Results by visual evidence and difficulty}\label{app:C.4}

\noindent\textbf{Dual-image input with external regions.} Figure~\ref{fig:app-external-region-cues} reports accuracy on Point actions for the configurations in Appendix~\ref{app:C.2}.

\begin{figure}[tbp]
\centering
\includegraphics[width=\linewidth]{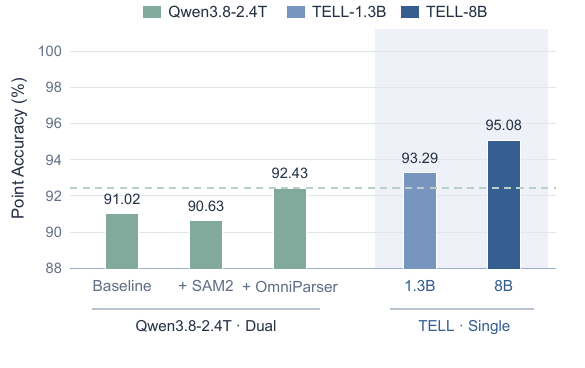}
\caption{Joint semantic accuracy (\%) on 1,281 Point actions with dual-image input and external region assistance. TELL uses single-image input.}
\label{fig:app-external-region-cues}
\end{figure}

OmniParser assistance improves accuracy, whereas SAM2 does not. Even with both screenshots and external region cues, Qwen3.8-2.4T's Point accuracy remains below single-image TELL-1.3B and TELL-8B.

\begin{table}[tbp]
\centering\small\setlength{\parskip}{0pt}
\caption{Joint semantic accuracy (\%) with different visual evidence.}
\label{tab:A2}\label{tab:app-C4}
\par{\small\raggedright (a) Single-image versus dual-image input.\par}\vspace{2pt}
\begingroup
\small
\setlength{\tabcolsep}{2pt}
\setlength{\availabletablewidth}{\dimexpr\linewidth-16pt\relax}
\begin{tabular}{@{}>{\raggedright\arraybackslash}p{0.3200\availabletablewidth}>{\centering\arraybackslash}p{0.1400\availabletablewidth}>{\centering\arraybackslash}p{0.1800\availabletablewidth}>{\centering\arraybackslash}p{0.1900\availabletablewidth}>{\centering\arraybackslash}p{0.1700\availabletablewidth}@{}}
\toprule
\textbf{Model} & \textbf{Images} & \textbf{Overall} & \textbf{Standard} & \textbf{Hard} \\
\midrule
TELL-1.3B & Single & 92.50 & 96.10 & 88.01 \\
TELL-8B & Single & \textbf{94.54} & \textbf{97.29} & \textbf{91.11} \\
TELL-8B & Dual & 94.30 & 96.86 & \textbf{91.11} \\
\midrule
Qwen3-VL-8B & Dual & 72.81 & 78.57 & 65.63 \\
Qwen3.8-2.4T & Dual & 92.08 & 95.67 & 87.60 \\
Claude Opus 5 & Dual & 93.52 & 96.21 & 90.16 \\
\bottomrule
\end{tabular}
\endgroup
\par\vspace{5pt}
\par{\small\raggedright (b) External region assistance for point actions; TELL uses single-image input.\par}\vspace{2pt}
\begingroup
\small
\setlength{\tabcolsep}{2pt}
\setlength{\availabletablewidth}{\dimexpr\linewidth-16pt\relax}
\begin{tabular}{@{}>{\raggedright\arraybackslash}p{0.3000\availabletablewidth}>{\centering\arraybackslash}p{0.1700\availabletablewidth}>{\centering\arraybackslash}p{0.1600\availabletablewidth}>{\centering\arraybackslash}p{0.2000\availabletablewidth}>{\centering\arraybackslash}p{0.1700\availabletablewidth}@{}}
\toprule
\textbf{Setting} & \textbf{Overall} & \textbf{Point} & \textbf{Standard} & \textbf{Hard} \\
\midrule
Dual & 92.08 & 91.02 & 95.67 & 87.60 \\
+ SAM2 & 91.78 & 90.63 & 94.91 & 87.87 \\
+ OmniParser & 93.16 & 92.43 & 96.43 & 89.08 \\
\midrule
TELL-1.3B & 92.50 & 93.29 & 96.10 & 88.01 \\
TELL-8B & \textbf{94.54} & \textbf{95.08} & \textbf{97.29} & \textbf{91.11} \\
\bottomrule
\end{tabular}
\endgroup
\par\vspace{3pt}{\small\raggedright Note: In (b), the first three settings use Qwen3.8-2.4T. The Overall, Standard, and Hard columns cover all action types; the Point column includes only Point actions. Region assistance changes only the 1,281 Point predictions; Type and Swipe reuse the ordinary dual-image predictions. Appendix~\ref{app:C.2} details the assisted inputs and output field configurations.\par}
\par
\end{table}

Single-image TELL-8B achieves similar overall joint semantic accuracy to its dual-image variant and higher accuracy than the general VLM configurations with dual images or region assistance in Table~\ref{tab:app-C4}.

\subsection{Action explanation failure cases}\label{app:C.5}

\begin{figure*}[tbp]
\centering
\includegraphics[width=\linewidth]{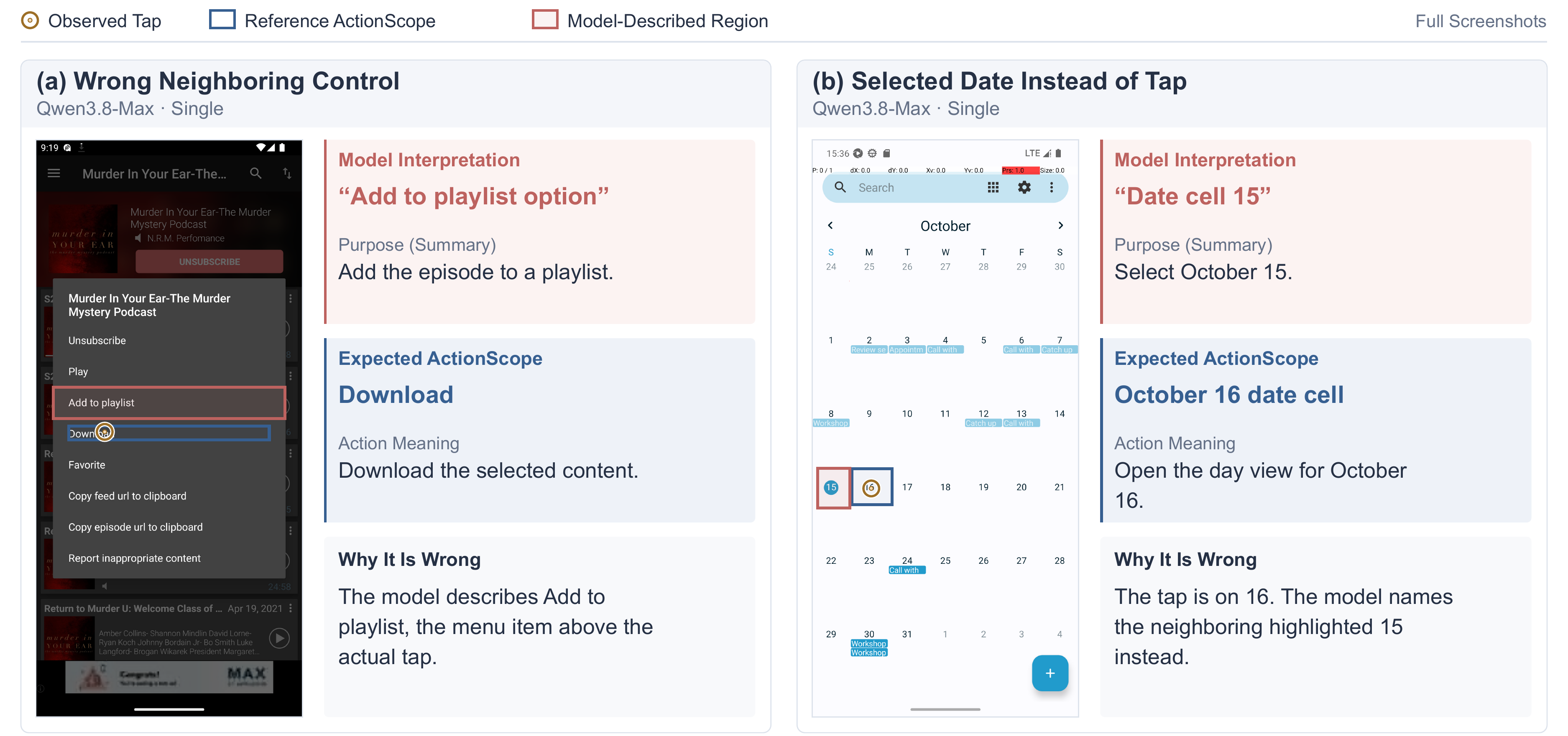}
\caption{Qwen3.8-Max failures without auxiliary regions: (a) Download is described as Add to playlist; (b) a tap on October 16 is described as selecting the highlighted October 15.}
\label{fig:app-C1}
\end{figure*}

\begin{figure*}[tbp]
\centering
\includegraphics[width=\linewidth]{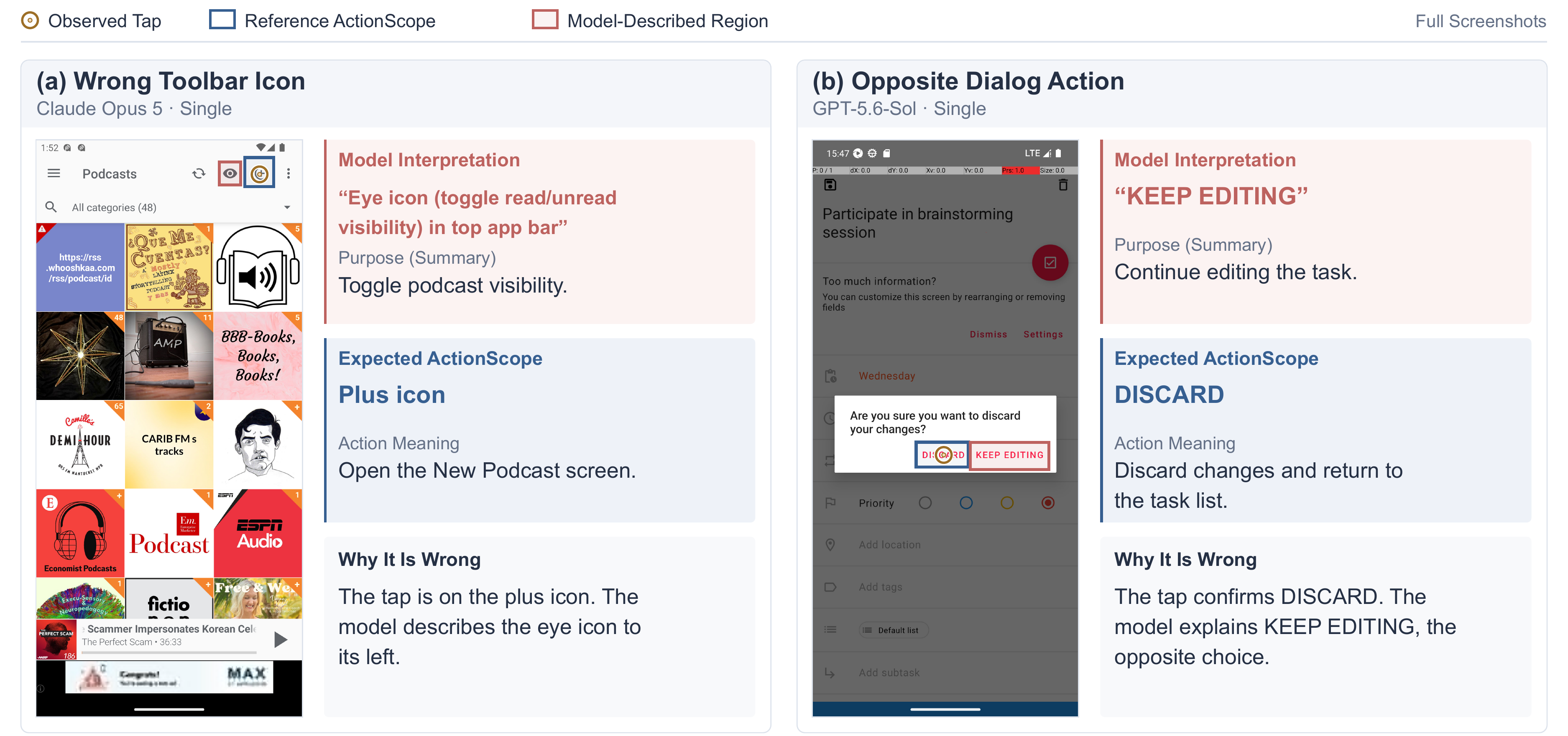}
\caption{Single-image control confusion without auxiliary regions: (a) Claude Opus 5 describes the Eye icon instead of Plus; (b) GPT-5.6-Sol describes Keep Editing instead of Discard.}
\label{fig:app-without-scope}
\end{figure*}

\begin{figure*}[tbp]
\centering
\includegraphics[width=\linewidth]{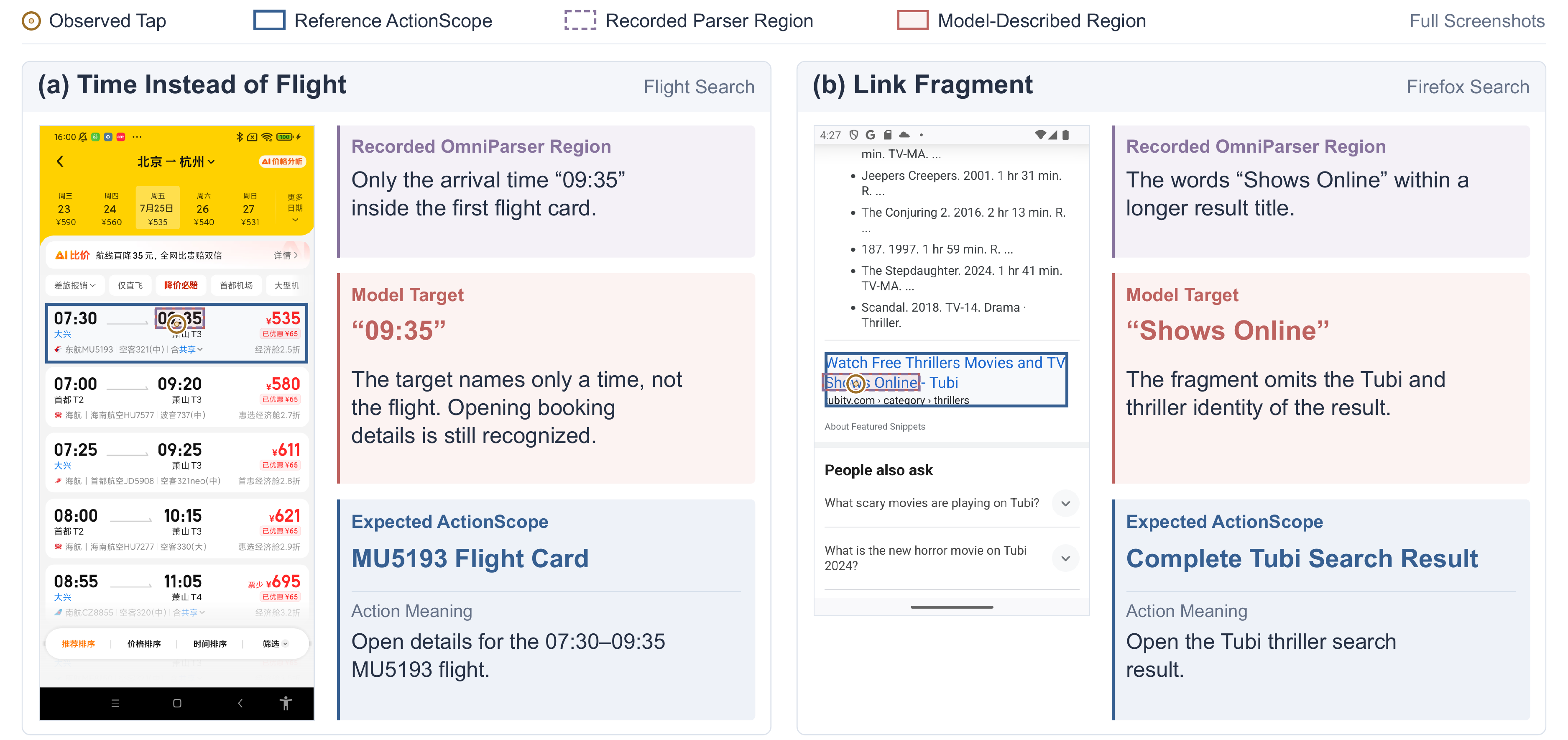}
\caption{Incomplete target identities with OmniParser: (a) arrival time ``09:35'' instead of the MU5193 flight card; (b) a title fragment instead of the complete Tubi search result. Purple dashed boxes show parser regions.}
\label{fig:app-C2}
\end{figure*}

\begin{figure*}[tbp]
\centering
\includegraphics[width=\linewidth]{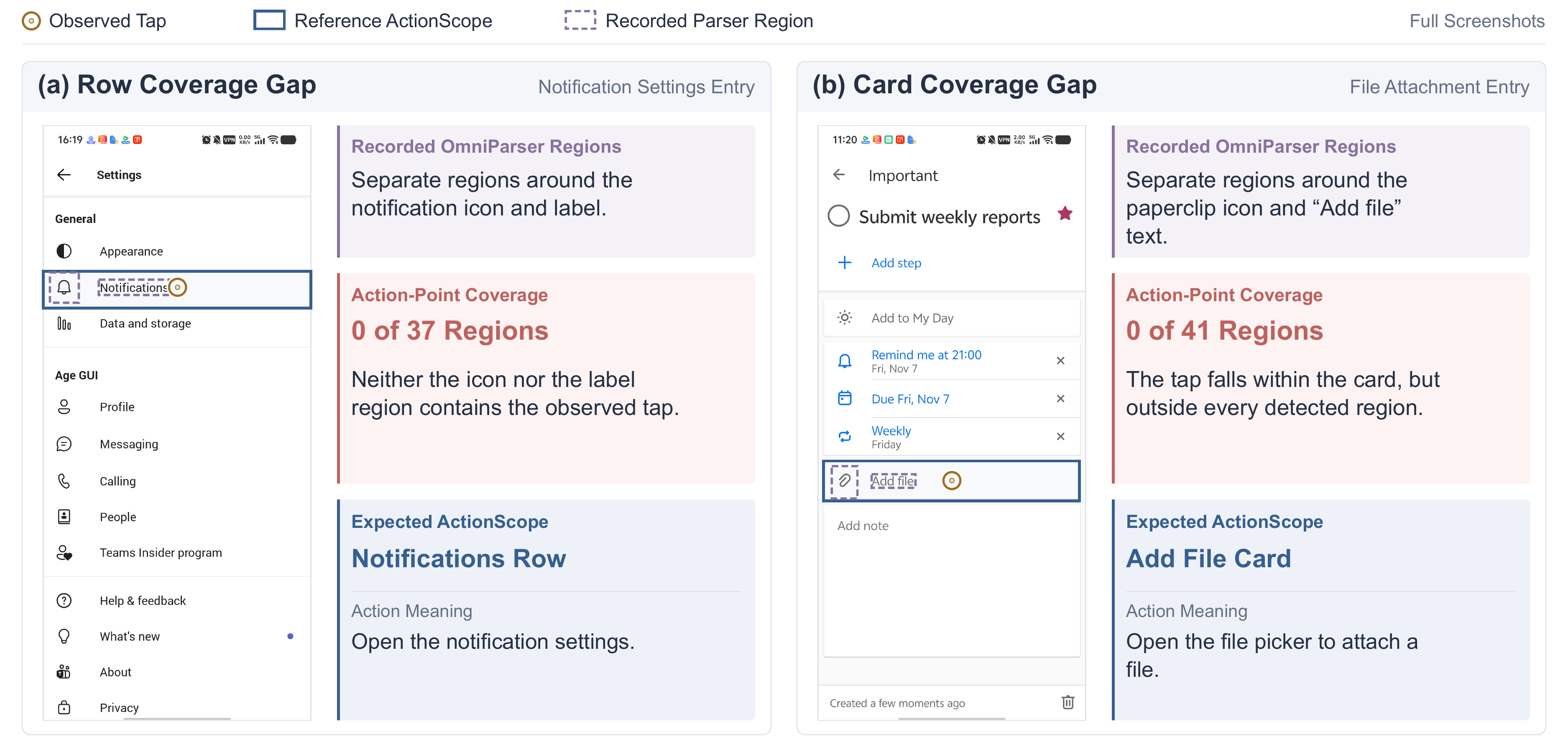}
\caption{OmniParser coverage gaps: (a) Notifications; (b) Add file. Neither action point lies in a detected region.}
\label{fig:app-omni-coverage}
\end{figure*}

\begin{figure*}[tbp]
\centering
\includegraphics[width=\linewidth]{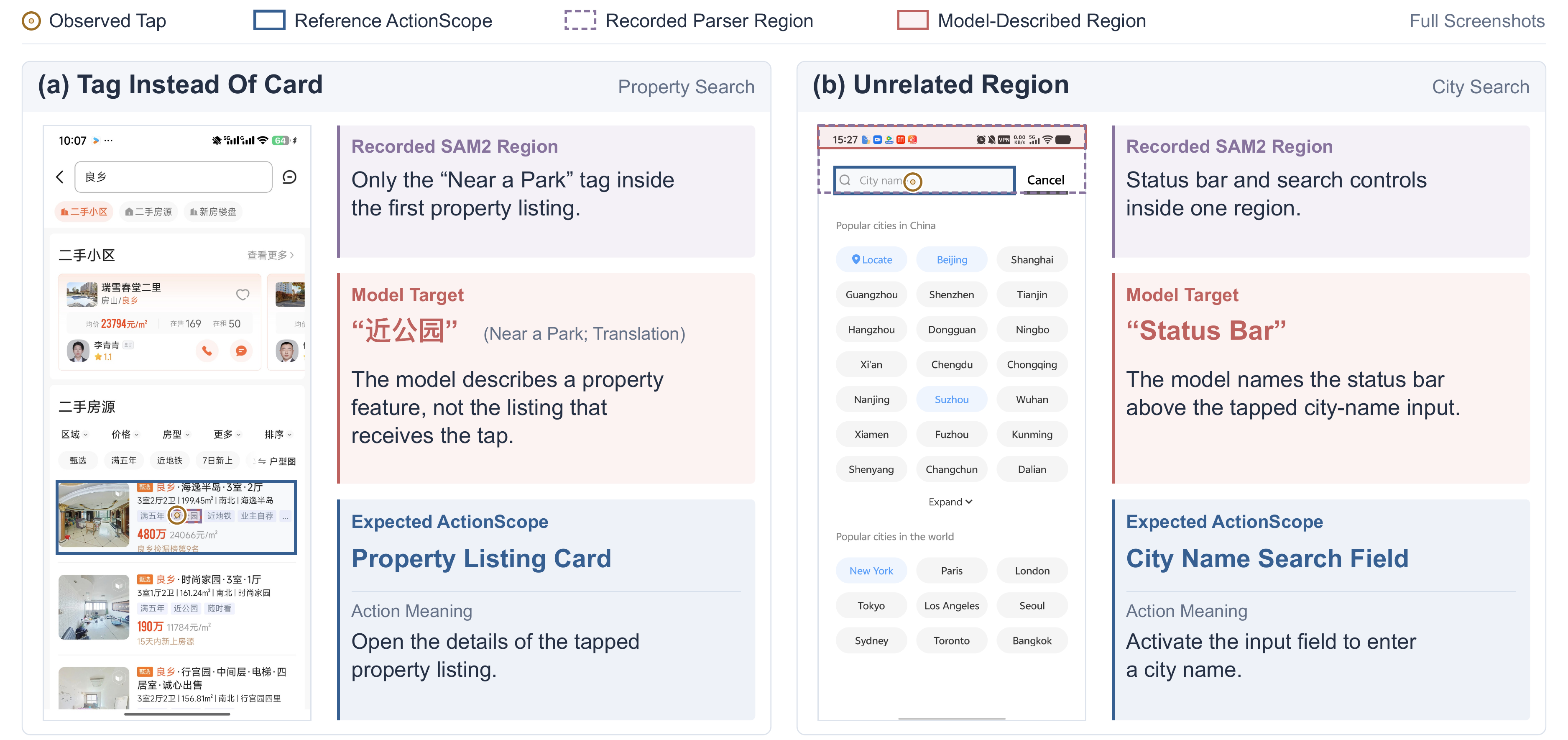}
\caption{SAM2-assisted target errors: (a) a feature tag instead of its listing; (b) the status bar instead of the search field.}
\label{fig:app-sam2}
\end{figure*}

\begin{figure*}[tbp]
\centering
\includegraphics[width=\linewidth]{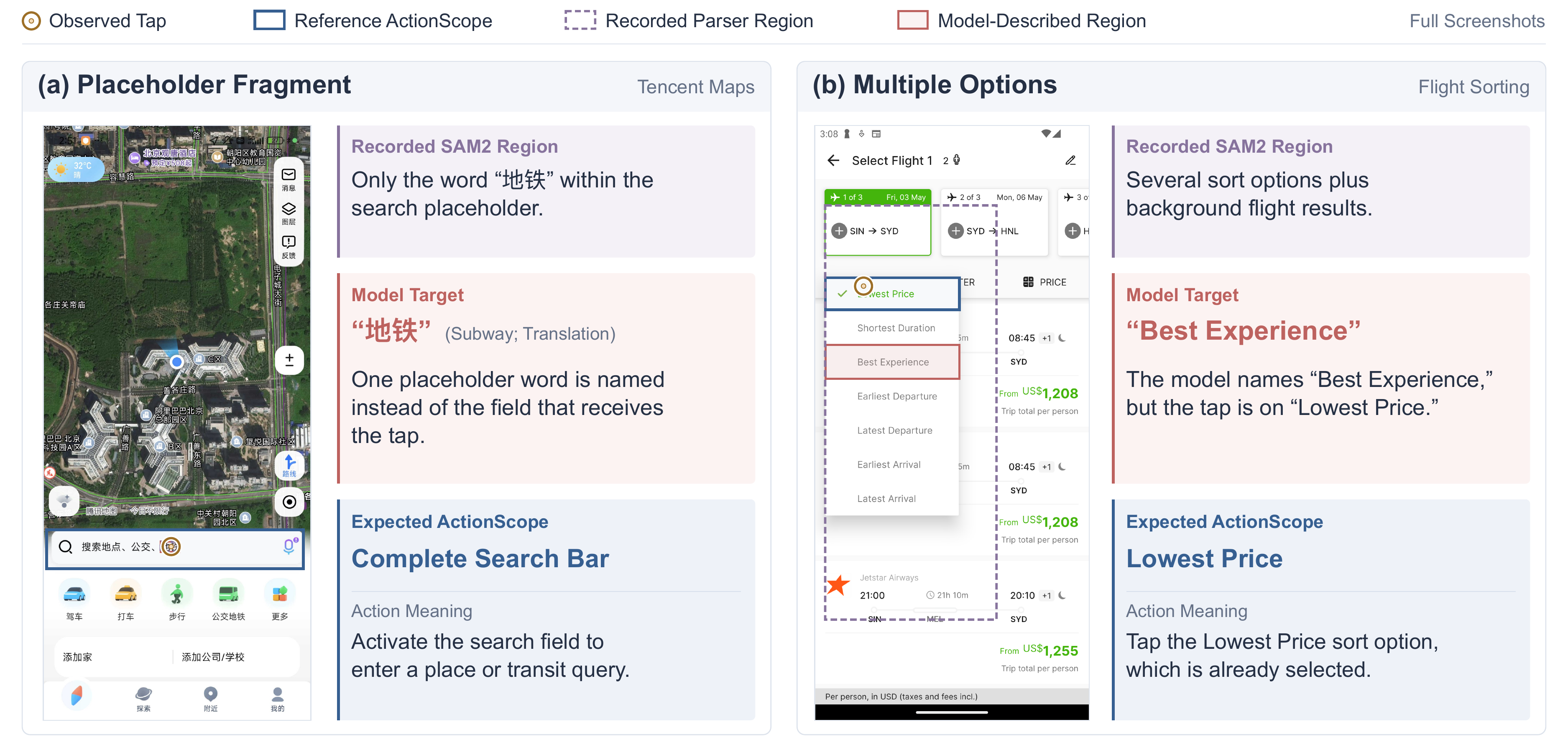}
\caption{SAM2-assisted target errors: (a) a fragment of the search placeholder; (b) the wrong sorting option.}
\label{fig:app-sam2-options}
\end{figure*}

\begin{figure*}[tbp]
\centering
\includegraphics[width=\linewidth]{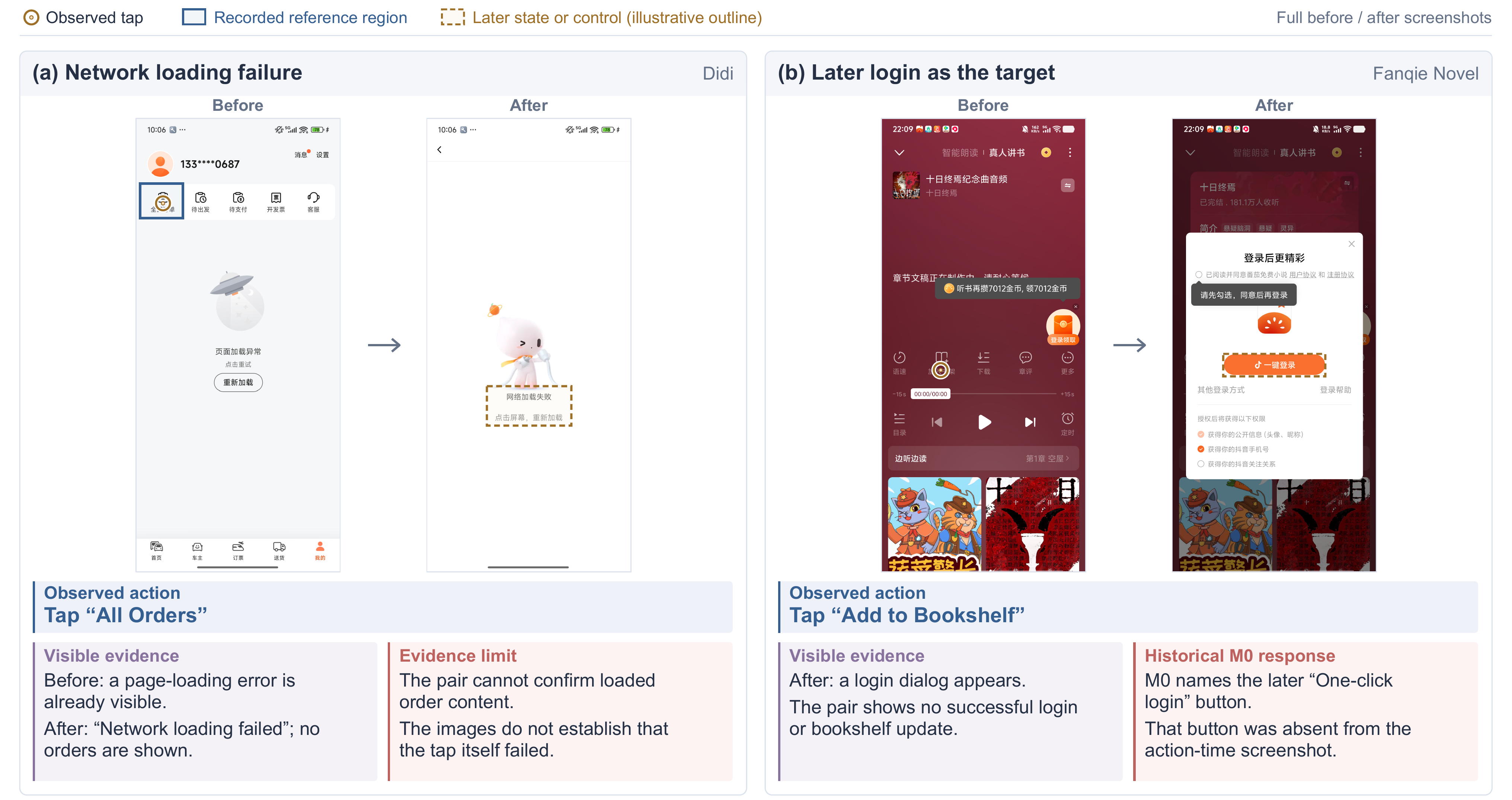}
\caption{Post-action screenshot limitations: (a) a network error obscures the outcome; (b) a later login button is mistaken for the original receiver. Screenshot pairs follow chronological order; dashed outlines mark the relevant post-action content.}
\label{fig:app-post-state}
\end{figure*}

Figures~\ref{fig:app-C1}--\ref{fig:app-post-state} distinguish explanation errors from limitations of auxiliary evidence. Each figure contains two cases with full original screenshots. Gold rings mark recorded Point actions, blue boxes show available reference ActionScopes, and coral outlines illustrate the targets named in model descriptions. The coral outlines are illustrative, not predicted bounding boxes. Target strings are verbatim, and purpose descriptions are condensed.

\noindent\textbf{Failures without auxiliary regions.} These four cases use single-image results from Qwen3.8-Max, Claude Opus 5, and GPT-5.6-Sol without auxiliary regions. They illustrate target misattribution and confusion between control functions (Figures~\ref{fig:app-C1} and~\ref{fig:app-without-scope}).

\noindent\textbf{OmniParser limitations.} Figure~\ref{fig:app-C2} shows explanations that name a fragment of the receiver when the parser region covers only that fragment. Figure~\ref{fig:app-omni-coverage} shows failure to cover the action point. These no-hit cases trigger the ordinary dual-image fallback in Appendix~\ref{app:C.2}; they do not establish a downstream prediction error.

\noindent\textbf{SAM2 limitations.} Figures~\ref{fig:app-sam2} and~\ref{fig:app-sam2-options} show regions that isolate metadata, mix UI components, or span competing actions. These examples use Qwen3.8-2.4T (Qwen3.8-Max API) with the region-assisted configuration in Appendix~\ref{app:C.2}.

\noindent\textbf{Post-action screenshot limitations.} Figure~\ref{fig:app-post-state} contrasts incomplete outcome evidence in Didi with target misattribution in the bookshelf example. The latter uses Qwen3.5-Flash's coordinate-only, dual-image baseline.

\subsection{ActionScope and conventional element boxes}\label{app:C.6}

\noindent\textbf{Controlled region comparison.} We compare region sources on 1,281 clicks and long presses, holding the Qwen3.8-2.4T explanation model, prompts, action information, history, and evaluation procedure fixed. SAM2 and OmniParser use the box generation and selection rules in Table~\ref{tab:app-C2}, while TELL-8B supplies only predicted ActionScope boxes. Qwen generates explanations in all three configurations. With a box, it receives the pre-action screenshot marked with the box and the unmarked region crop; without a box, it receives the unmarked pre-action screenshot. Samples without boxes remain in the evaluation.

\noindent\textbf{Geometric localization quality.} Each reference box was manually annotated and checked, followed by two rounds of review and correction by different reviewers. Table~\ref{tab:app-C5}(b) reports mean intersection over union (IoU) over samples with boxes and the proportion of all 1,281 actions with IoU $\geq$ 0.50. Missing boxes count as failing this threshold.

\begin{table}[tbp]
\centering\small\setlength{\parskip}{0pt}
\caption{Comparison of region sources on 1,281 Point actions.}
\label{tab:app-C5}
\par{\small\raggedright (a) Explanation accuracy and missing boxes when Qwen3.8-2.4T uses regions from different sources. TELL-8B supplies only region boxes.\par}\vspace{2pt}
\begingroup
\setlength{\tabcolsep}{3pt}
\setlength{\availabletablewidth}{\dimexpr\linewidth-18pt\relax}
\renewcommand{\arraystretch}{1.08}
\begin{tabular}{@{}>{\raggedright\arraybackslash}p{0.3200\availabletablewidth}>{\centering\arraybackslash}p{0.2900\availabletablewidth}>{\centering\arraybackslash}p{0.1800\availabletablewidth}>{\centering\arraybackslash}p{0.2100\availabletablewidth}@{}}
\toprule
\textbf{Region source} & \textbf{Correct/total} & \textbf{Acc. (\%)} & \textbf{Missing (n)} \\
\midrule
SAM2 & 1,025/1,281 & 80.02 & 49 \\
OmniParser & 1,087/1,281 & 84.86 & 217 \\
TELL-8B ActionScope & 1,208/1,281 & 94.30 & 0 \\
\bottomrule
\end{tabular}
\endgroup
\par\vspace{5pt}
\par{\small\raggedright (b) Geometric agreement with human reference boxes.\par}\vspace{2pt}
\begingroup
\setlength{\tabcolsep}{3pt}
\setlength{\availabletablewidth}{\dimexpr\linewidth-18pt\relax}
\renewcommand{\arraystretch}{1.08}
\begin{tabular}{@{}>{\raggedright\arraybackslash}p{0.2700\availabletablewidth}>{\centering\arraybackslash}p{0.3300\availabletablewidth}>{\centering\arraybackslash}p{0.1700\availabletablewidth}>{\centering\arraybackslash}p{0.2300\availabletablewidth}@{}}
\toprule
\textbf{Method} & \textbf{With boxes} & \textbf{Mean IoU} & \textbf{IoU $\geq$ 0.50}\newline\textbf{(\%)} \\
\midrule
SAM2 & 1,232 (96.17\%) & 0.2778 & 20.30 \\
OmniParser & 1,064 (83.06\%) & 0.5725 & 55.19 \\
TELL-1.3B & 1,281 (100\%) & 0.7263 & 86.65 \\
TELL-8B & 1,281 (100\%) & 0.7504 & 86.96 \\
\bottomrule
\end{tabular}
\endgroup
\par
\end{table}

Both TELL models provide boxes for every evaluated action and exceed SAM2 and OmniParser in mean IoU and the proportion with IoU $\geq$ 0.50.

\noindent\textbf{Human evaluation across action types.} We also evaluate the regions predicted by both single-image TELL models on all 1,666 actions. Human reviewers judge whether each box unambiguously identifies the actual action recipient. A box that is larger or smaller than the reference still counts as identifying the correct recipient if its target is unambiguous. Geometric agreement is measured separately by IoU. Two reviewers independently assess all 1,666 predictions from each model. Their binary judgments disagree on 4 TELL-1.3B predictions and 8 TELL-8B predictions, or 0.24\% and 0.48\% of the evaluation set. The final statistics use the second reviewer's judgments.

\begin{table}[tbp]
\centering\small\setlength{\parskip}{0pt}
\caption{Box target accuracy and geometric localization quality over 1,666 actions. Counts are in parentheses.}
\label{tab:app-C6}
\begingroup
\setlength{\tabcolsep}{3pt}
\setlength{\availabletablewidth}{\dimexpr\linewidth-12pt\relax}
\renewcommand{\arraystretch}{1.08}
\begin{tabular}{@{}>{\raggedright\arraybackslash}p{0.4400\availabletablewidth}>{\raggedleft\arraybackslash}p{0.2800\availabletablewidth}>{\raggedleft\arraybackslash}p{0.2800\availabletablewidth}@{}}
\toprule
\textbf{Metric} & \textbf{TELL-1.3B} & \textbf{TELL-8B} \\
\midrule
Box target acc. (\%) & 97.18 {\footnotesize(1,619)} & 97.24 {\footnotesize(1,620)} \\
\midrule
Mean IoU & 0.7433 & 0.7726 \\
IoU $\geq$ 0.50 (\%) & 87.09 {\footnotesize(1,451)} & 88.36 {\footnotesize(1,472)} \\
\bottomrule
\end{tabular}
\endgroup
\par
\end{table}

\noindent\textbf{Localization quality and semantic correctness.} Using the semantic judgments reported in the main text, we group predictions by the correctness of their target and purpose descriptions. Each percentage in Table~\ref{tab:app-C7} uses the corresponding semantic group's sample count as its denominator.

\begin{table*}[tbp]
\centering\small\setlength{\parskip}{0pt}
\caption{Localization quality grouped by semantic correctness.}
\label{tab:app-C7}
\begingroup
\setlength{\tabcolsep}{3pt}
\setlength{\availabletablewidth}{\dimexpr\linewidth-30pt\relax}
\renewcommand{\arraystretch}{1.08}
\begin{tabular}{@{}>{\raggedright\arraybackslash}p{0.1800\availabletablewidth}>{\raggedright\arraybackslash}p{0.1700\availabletablewidth}>{\centering\arraybackslash}p{0.1300\availabletablewidth}>{\centering\arraybackslash}p{0.2100\availabletablewidth}>{\centering\arraybackslash}p{0.1300\availabletablewidth}>{\centering\arraybackslash}p{0.1800\availabletablewidth}@{}}
\toprule
\textbf{Model} & \textbf{Semantics} & \textbf{Samples} & \textbf{Box target acc. (\%)} & \textbf{Mean IoU} & \textbf{IoU $\geq$ 0.50 (\%)} \\
\midrule
TELL-1.3B & Correct & 1,541 & 98.70 & 0.7584 & 89.16 \\
TELL-1.3B & Incorrect & 125 & 78.40 & 0.5573 & 61.60 \\
\midrule
TELL-8B & Correct & 1,575 & 98.73 & 0.7841 & 89.84 \\
TELL-8B & Incorrect & 91 & 71.43 & 0.5727 & 62.64 \\
\bottomrule
\end{tabular}
\endgroup
\par
\end{table*}

For both models, correctly explained actions have higher box target accuracy and IoU, showing an association between localization quality and explanation correctness.

\subsection{Unseen applications and historical context}\label{app:C.7}

\noindent\textbf{Data and evaluation setting.} This evaluation covers 110 applications absent from TELL's training data. It uses 359 complete trajectories randomly sampled from AndroidControl, with 888 scored actions. We compare the single-image, five-field versions of TELL-1.3B and TELL-8B with single-image Qwen3.8-2.4T. All three history settings use the same scored actions, action parameters, and fixed screenshots selected according to Appendix~\ref{app:C.2}, without external region boxes.

\noindent\textbf{History settings.} History is \texttt{null} at the first step of each trajectory. Reference history supplies the dataset-provided screen and action descriptions from the preceding step. Recursive history follows the recorded trajectory in order and uses the evaluated model's own preceding-step descriptions as history for the next step. Predictions are not carried across trajectories. The no-history setting removes the preceding-step descriptions. All settings use the joint semantic evaluation protocol in Appendix~\ref{app:A.2}, with generation failures counted as incorrect.

Main-text Table~\ref{tab:unseen-history} reports overall joint semantic accuracy, using all 888 scored actions as the denominator.

\subsection{Inference cost and accuracy}\label{app:C.8}

Overall joint semantic accuracy in Table~\ref{tab:app-C9} is measured on all 1,666 evaluation actions, and cost is estimated per 100 action explanations. TELL runs on one RTX 4090 at high GPU utilization, with cost calculated from the AutoDL rental price at the time of the experiment. Qwen's cost uses the actual token consumption and API price.

\begin{table}[tbp]
\centering\small\setlength{\parskip}{0pt}
\caption{Accuracy and inference cost of single-image TELL and Qwen3.8-Max with dual-image input and OmniParser boxes.}
\label{tab:app-C9}
\begingroup
\setlength{\tabcolsep}{3pt}
\setlength{\availabletablewidth}{\dimexpr\linewidth-18pt\relax}
\renewcommand{\arraystretch}{1.08}
\begin{tabular}{@{}>{\raggedright\arraybackslash}p{0.2700\availabletablewidth}>{\raggedright\arraybackslash}p{0.2300\availabletablewidth}>{\centering\arraybackslash}p{0.1800\availabletablewidth}>{\centering\arraybackslash}p{0.3200\availabletablewidth}@{}}
\toprule
\textbf{Model} & \textbf{Visual input} & \textbf{Overall (\%)} & \textbf{Cost per 100} \\
\midrule
Qwen3.8-Max & Dual + OmniParser & 93.16 & $\approx$\$0.40 \\
TELL-1.3B & Single & 92.50 & \$0.0031--0.0034 \\
TELL-8B & Single & 94.54 & \$0.0088 \\
\bottomrule
\end{tabular}
\endgroup
\par\vspace{3pt}{\small\raggedright Note: Costs are in dollars. Qwen falls back to dual-image input when no box is available. Its cost includes API calls only and excludes box generation.\par}
\end{table}

\section{Downstream training utility}\label{app:D}

Both experiments use single-image TELL-8B to generate descriptions and \nolinkurl{qwen3.8-flash} \citep{qwen2026qwen38flash} with thinking disabled to convert them into training instructions. We compare models trained on original and reconstructed instructions while holding images, action labels, backbones, and training settings fixed.

\subsection{Offline GUI navigation}\label{app:D.1}

All three supervision sets use the same 1,500 GUIOdyssey trajectories and 24,352 action steps, with the textual supervision listed in Table~\ref{tab:app-D1}.

\begin{table}[tb]
\centering\small\setlength{\parskip}{0pt}
\caption{Trajectory-level textual supervision.}
\label{tab:app-D1}
\begingroup
\setlength{\tabcolsep}{3pt}
\setlength{\availabletablewidth}{\dimexpr\linewidth-12pt\relax}
\renewcommand{\arraystretch}{1.08}
\begin{tabular}{@{}>{\raggedright\arraybackslash}p{0.1400\availabletablewidth}>{\raggedright\arraybackslash}p{0.3800\availabletablewidth}>{\raggedright\arraybackslash}p{0.4800\availabletablewidth}@{}}
\toprule
\textbf{Group} & \textbf{Trajectory task goal} & \textbf{Low-level instruction (LLI)} \\
\midrule
A & Original dataset task goal & Original dataset LLI \\
B & Original dataset task goal & LLI reconstructed from TELL descriptions \\
C & Task goal reconstructed from the complete semantic trajectory & LLI reconstructed from TELL descriptions \\
\bottomrule
\end{tabular}
\endgroup
\par
\end{table}

Groups B and C combine each step's target and purpose into one LLI using the prompt in Appendix~\ref{app:F.7}. Group C also reconstructs each task goal offline from TELL's screen and action descriptions and action records across the complete trajectory, with the original dataset goal withheld. It then checks the reconstructed goal, entities, and constraints against the trajectory.

Each group independently trains a LoRA adapter for the language modules of Qwen3-VL-2B-Instruct, covering the attention and feed-forward linear modules in Appendix~\ref{app:C.1}. The visual modules and original parameters remain frozen. Inputs contain the current pre-action screenshot, the group's task goal for the complete trajectory, and the complete preceding LLI history without truncation. Future screenshots and future step descriptions are excluded. Outputs contain the current LLI and action. Table~\ref{tab:app-D4} summarizes training settings shared across supervision groups.

To evaluate transfer across datasets, we sample 500 complete trajectories without WAIT from AndroidControl High with a fixed random seed. All groups use the original task goals provided by AndroidControl during testing. We exclude 168 \nolinkurl{open_app} actions, which are absent from training, leaving 2,304 scored steps. Following GUIOdyssey \citep{lu2025guiodyssey}, we match action types and parameters using the same scoring implementation for all groups and count invalid outputs as incorrect.

Table~\ref{tab:app-D2} gives the evaluation protocol for both history settings.

\begin{table}[tb]
\centering\small\setlength{\parskip}{0pt}
\caption{Evaluation under two history settings.}
\label{tab:app-D2}
\begingroup
\setlength{\tabcolsep}{3pt}
\setlength{\availabletablewidth}{\dimexpr\linewidth-12pt\relax}
\renewcommand{\arraystretch}{1.08}
\begin{tabular}{@{}>{\raggedright\arraybackslash}p{0.2200\availabletablewidth}>{\raggedright\arraybackslash}p{0.3900\availabletablewidth}>{\raggedright\arraybackslash}p{0.3900\availabletablewidth}@{}}
\toprule
\textbf{Setting} & \textbf{Reference history} & \textbf{Self-generated history} \\
\midrule
History content & Preceding LLIs provided by the dataset & LLIs generated by the model at preceding steps \\
\nolinkurl{open_app} & Unscored; its description remains in history & Unscored and omitted from history \\
After an error & Predict the next step independently with the original history & Stop at the first error or invalid output \\
Main statistics & Step accuracy (action match rate) over all 2,304 steps & Correct steps and trajectory accuracy over 500 trajectories \\
\bottomrule
\end{tabular}
\endgroup
\par
\end{table}

Both settings use offline prediction on fixed screenshots, with metrics defined in main-text Table~\ref{tab:4}. The setting with self-generated history requires valid outputs for both the current action and LLI.

Table~\ref{tab:app-navigation-full} reports the complete navigation results, including step accuracy by action type.

\begin{table*}[t]
\centering\small\setlength{\parskip}{0pt}
\caption{Full offline GUI navigation results on AndroidControl High. Reference-history step accuracy (\%), including the action breakdown, and generated-history results expand main-text Table~\ref{tab:4}.}
\label{tab:app-navigation-full}
\begingroup
\small
\setlength{\tabcolsep}{2.5pt}
\setlength{\availabletablewidth}{\dimexpr\linewidth-35.0pt\relax}
\begin{tabular}{@{}>{\raggedright\arraybackslash}p{0.1600\availabletablewidth}>{\centering\arraybackslash}p{0.0950\availabletablewidth}>{\centering\arraybackslash}p{0.0850\availabletablewidth}>{\centering\arraybackslash}p{0.1000\availabletablewidth}>{\centering\arraybackslash}p{0.0800\availabletablewidth}>{\centering\arraybackslash}p{0.1050\availabletablewidth}>{\centering\arraybackslash}p{0.2100\availabletablewidth}>{\centering\arraybackslash}p{0.1650\availabletablewidth}@{}}
\toprule
\textbf{Setting} & \multicolumn{5}{>{\centering\arraybackslash}p{\dimexpr0.4650\availabletablewidth+20.0pt\relax}}{\textbf{Reference history}} & \multicolumn{2}{>{\centering\arraybackslash}p{\dimexpr0.3750\availabletablewidth+5.0pt\relax}@{}}{\textbf{Generated history}} \\
\cmidrule(lr){2-6}\cmidrule(lr){7-8}
\textbf{} & \textbf{Point} & \textbf{Type} & \textbf{Swipe} & \textbf{Back} & \textbf{Overall} & \textbf{Correct steps} & \textbf{Traj. acc.} \\
\cmidrule(lr){1-1}\cmidrule(lr){2-6}\cmidrule(lr){7-8}
Backbone & 14.57 & 79.44 & 8.31 & 1.05 & 17.97 & 59 & 1.60 \\
\midrule
A & 53.02 & 87.22 & 22.49 & 4.21 & 48.26 & 411 & 15.60 \\
B & 57.35 & 82.78 & 35.45 & 8.42 & \textbf{53.43} & \textbf{501} & \textbf{18.40} \\
C & 54.88 & 82.22 & 25.43 & 37.89 & 51.09 & 484 & 17.80 \\
\bottomrule
\end{tabular}
\endgroup
\par\vspace{3pt}{\small\raggedright Note: Correct steps sums correct predictions before the first failure across trajectories. Traj. acc. is the percentage of 500 trajectories with all evaluated actions correct.\par}
\par
\end{table*}

\subsection{GUI grounding}\label{app:D.2}

Original and reconstructed instructions are paired by sample, with identical images, target points, and ordering. From approximately 50K examples, we remove a pair if either instruction exceeds 512 characters. Each resulting set contains 49,979 examples: 29,979 from AutoGUI Android, 9,998 from Widget Captioning, and 10,002 from AMEX functionality.

The text model receives only the target and purpose generated by TELL from the screenshot and click coordinates, without the original instruction, image, coordinates, or history. It rewrites the joint meaning of both fields as one grounding instruction, preserving the target identity, function, distinguishing details, and original interface text without adding actions or outcomes (Appendix~\ref{app:F.7}).

Both groups start from the original general VLM SmolVLM2-2.2B-Instruct and update all language modules while freezing the visual encoder and connector. The input is one screenshot and the complete grounding instruction; the output is a normalized point. Both groups use the training settings in Table~\ref{tab:app-D4}.

Both groups are evaluated with identical test images, instructions, and decoding settings on the benchmarks in Table~\ref{tab:app-D3}.

\begin{table}[tb]
\centering\small\setlength{\parskip}{0pt}
\caption{Downstream grounding evaluation.}
\label{tab:app-D3}
\begingroup
\setlength{\tabcolsep}{3pt}
\setlength{\availabletablewidth}{\dimexpr\linewidth-12pt\relax}
\renewcommand{\arraystretch}{1.08}
\begin{tabular}{@{}>{\raggedright\arraybackslash}p{0.5600\availabletablewidth}>{\centering\arraybackslash}p{0.1400\availabletablewidth}>{\raggedright\arraybackslash}p{0.3000\availabletablewidth}@{}}
\toprule
\textbf{Test set} & \textbf{Samples} & \textbf{Aggregation} \\
\midrule
ScreenSpot v2 mobile \citep{wu2025osatlas} & 501 & Per-sample accuracy \\
MoTIF click \citep{burns2022motif} & 1,119 & Per-sample accuracy \\
AndroidControl click-500 \citep{li2024androidcontrol} & 500 & Per-sample accuracy \\
MMBench-GUI L2 mobile \citep{wang2026mmbenchgui} & 1,355 & Per-sample accuracy \\
UI-I2E-Bench mobile \citep{liu2025uie2isynth} & 705 & Per-sample accuracy \\
\bottomrule
\end{tabular}
\endgroup
\par
\end{table}

Invalid outputs remain in the denominator. Both groups produce valid formats for every sample.

\begin{table}[tb]
\centering\small\setlength{\parskip}{0pt}
\caption{Downstream training configurations. Settings are shared across supervision groups within each task. Both tasks use AdamW, 3\% warmup, cosine decay, and loss on answer tokens only. The final second-epoch weights are used throughout.}
\label{tab:app-D4}
\begingroup
\setlength{\tabcolsep}{5pt}
\setlength{\availabletablewidth}{\dimexpr\linewidth-20pt\relax}
\renewcommand{\arraystretch}{1.08}
\begin{tabular}{@{}>{\raggedright\arraybackslash}p{0.3000\availabletablewidth}>{\centering\arraybackslash}p{0.3500\availabletablewidth}>{\centering\arraybackslash}p{0.3500\availabletablewidth}@{}}
\toprule
\textbf{Setting} & \textbf{Offline navigation} & \textbf{Grounding} \\
\midrule
Backbone & Qwen3-VL-2B-Instruct & SmolVLM2-2.2B-Instruct \\
Language updates & LoRA & Full fine-tuning \\
LoRA rank / alpha & 128 / 256 & -- \\
LoRA dropout & 0.05 & -- \\
Epochs & 2 & 2 \\
Effective batch size & 32 & 48 \\
Learning rate & $2\times10^{-5}$ & $5\times10^{-6}$ \\
\bottomrule
\end{tabular}
\endgroup
\par\vspace{3pt}{\small\raggedright Note: -- denotes not applicable or not specified here.\par}
\end{table}

\section{Additional related work}\label{app:E}

\subsection{GUI grounding and semantic understanding}\label{app:E.1}

SeeClick \citep{cheng2024seeclick} and UGround \citep{gou2025uground} predict action locations from screenshots and target descriptions. UGround uses no HTML or accessibility tree.

Widget Captioning \citep{li2020widget} describes specified widgets from widget images and interface structure, while Spotlight \citep{li2023spotlight} generates descriptions from screenshots and region boxes. Both receive a specified object as input. Action explanation first identifies the affected control or container.

AutoGUI \citep{li2025autogui} derives function annotations from changes before and after interaction and trains bidirectional mappings between functions and coordinates. Ferret-UI \citep{you2024ferretui} describes elements from point or region references, and its analysis covers interference from nearby text and composite-control recognition.

AutoGUI-v2 \citep{li2026autoguiv2} evaluates region- and element-level functional grounding and captioning, with multiple-choice questions for functional understanding. TELL generates open-ended target and purpose descriptions from raw actions and evaluates whether they refer to the actual interaction receiver.

\subsection{Semantic annotation of GUI trajectories}\label{app:E.2}

\begin{table*}[tbp]
\centering\small\setlength{\parskip}{0pt}
\caption{Models and inputs used to generate action semantics. TELL generates action descriptions directly after training. The other rows describe annotation or summarization methods.}
\label{tab:app-E1}
\begingroup
\setlength{\tabcolsep}{3pt}
\setlength{\availabletablewidth}{\dimexpr\linewidth-18pt\relax}
\renewcommand{\arraystretch}{1.08}
\begin{tabular}{@{}>{\raggedright\arraybackslash}p{0.1700\availabletablewidth}>{\raggedright\arraybackslash}p{0.2900\availabletablewidth}>{\raggedright\arraybackslash}p{0.3400\availabletablewidth}>{\raggedright\arraybackslash}p{0.2000\availabletablewidth}@{}}
\toprule
\textbf{Method} & \textbf{Evidence} & \textbf{Region information source} & \textbf{Semantic model} \\
\midrule
AitZ & Current screenshot, task, action & Click-region box from an external parser & GPT-4V \\
GUIOdyssey & Current screenshot, task, action, history & Location boxes for clicks and long presses & GPT-4o \\
OS-Genesis & Before/after screenshots, action & Element boxes from an accessibility tree or DOM & GPT-4o \\
GUI-ReWalk & Before/after screenshots, action, local images when applicable & Region records from an external parser & Unspecified \\
MobileA3gent & Current screenshot, readable action records & Coordinates matched to an accessibility tree to obtain element names & Qwen2-VL-7B \\
GUI-Rise & Current screenshot, task, action, history summary & No additional region hints & GPT-4o-mini \\
Small Models, Big Results & Current and adjacent screenshots, action & Target boxes and element names & Gemini 1.5 Flash-8B / Qwen2-VL-7B \\
TELL (ours) & One screenshot, raw action, previous-step text history & ActionScope predicted as part of its own generation & TELL-1.3B / TELL-8B \\
\bottomrule
\end{tabular}
\endgroup
\par
\end{table*}

Among the methods in Table~\ref{tab:app-E1}, AitZ \citep{zhang2024aitz} uses templates for some non-click actions. Its click descriptions depend on whether parsed regions match the receiver. Task instructions in GUIOdyssey \citep{lu2025guiodyssey} also supply intent information absent from ordinary interaction logs.

OS-Genesis \citep{sun2025osgenesis} performs interactions before inferring tasks and step descriptions, reducing reliance on predefined tasks. GUI-ReWalk \citep{lin2025guirewalk} uses OmniParser to obtain elements in its public implementation. Its parsed regions may mismatch the receiver, and later images may lack discernible feedback.

MobileA3gent \citep{wang2025mobilea3gent} further organizes step descriptions into high-level tasks. Object identity evidence may be absent when an application does not expose its controls or their names. GUI-Rise \citep{liu2025guirise} uses reasoning and history summaries to explain task progress and decision rationales.

\subsection{User behavior and proactive assistance}\label{app:E.3}

FingerTip 20K \citep{yang2026fingertip} collects real mobile interactions, context, and user-written task intentions for personalization and proactive task prediction. PersonalAlign \citep{lyu2026personalalign} constructs AndroidIntent from long-term interaction records with intent descriptions and extracts user preferences and recurring patterns to support personalized execution and proactive assistance. KnowU-Bench \citep{chen2026knowu} evaluates personalization and proactive action using user profiles and synthetic natural language behavior logs.

Small Models, Big Results \citep{cohen2025small} generates screen and action summaries before training a language model to infer intent over a sequence. Its element information comes from target boxes in Mind2Web, and coordinate-derived region hints and accessibility-tree element names in AndroidControl. GUIDE \citep{yang2026guide} infers user behavior, intent, and assistance needs from changes in desktop screen recordings. Video-based inference processes multiple frames and may introduce additional capture latency for on-device, per-action explanation. Our experiments evaluate description quality and downstream training utility, with personalization and proactive assistance left for future work.

\section{Prompts}\label{app:F}

This appendix gives the main prompts for TELL training, TELL-Curator, general VLM evaluation, the evaluation judge, and downstream label construction. Named placeholders denote per-sample variables. Rules shared across action branches appear once. English and Chinese labels use the corresponding generation branches, with English field names.

\subsection{TELL training questions}\label{app:F.1}

Each training sample combines a screen question with one question for the corresponding action type. The model outputs all five fields in a single autoregressive generation (Appendix~\ref{app:C.1}). The English templates follow. For Chinese answers, the final line is replaced with \texttt{\detokenize{Answer in Chinese.}}. For point actions, \texttt{\detokenize{{ACTION}}} is \nolinkurl{click} or \nolinkurl{long-press}.

\Needspace{4\baselineskip}
\noindent\textbf{Screen question}

\begin{Verbatim}[fontsize=\footnotesize,breaklines=true,breakanywhere=true,breaksymbolleft={},breaksymbolright={},samepage=false]
Describe the current screenshot and return:
current_page: the current app, page, dialog, or panel.
action_relevant_screen_info: visible information relevant to the action, without naming its target or purpose.
Use context only to disambiguate the screenshot.
Answer in English.
\end{Verbatim}

\Needspace{4\baselineskip}
\noindent\textbf{Point action question}

\begin{Verbatim}[fontsize=\footnotesize,breaklines=true,breakanywhere=true,breaksymbolleft={},breaksymbolright={},samepage=false]
Given the {ACTION} action at normalized x={x}, y={y} in the 0-1000 top-left coordinate system, return:
action_ui_bbox: the bbox of the complete clickable element or container containing the point.
action_ui_target: its short visible name.
action_purpose: its concise function or semantic meaning.
For a row, menu item, card, tab, or navigation item, include the whole container. Use context only to disambiguate the target.
For stateful controls, action_purpose must explicitly state the resulting state (for example, on or off, selected or unselected, checked or unchecked).
Answer in English.
\end{Verbatim}

\Needspace{4\baselineskip}
\noindent\textbf{Typing question}

\begin{Verbatim}[fontsize=\footnotesize,breaklines=true,breakanywhere=true,breaksymbolleft={},breaksymbolright={},samepage=false]
Given the TYPE action, return:
action_ui_bbox: the bbox of the editable field receiving the text.
action_ui_target: its short visible name.
action_purpose: briefly describe entering the new text shown in that field.
Use the previous action to locate the focused field, then verify the field and read its new text from the current screenshot. Do not copy text from context.
Answer in English.
\end{Verbatim}

\Needspace{4\baselineskip}
\noindent\textbf{Swipe question}

\begin{Verbatim}[fontsize=\footnotesize,breaklines=true,breakanywhere=true,breaksymbolleft={},breaksymbolright={},samepage=false]
Given a finger swipe {DIRECTION} from normalized ({x_start}, {y_start}) to ({x_end}, {y_end}) in the 0-1000 top-left coordinate system, return:
action_ui_bbox: the bbox of the complete visible area or control affected by the gesture.
action_ui_target: the visible area or control affected by the gesture.
action_purpose: the finger movement and its visible function.
Direction refers to finger movement. Use context only to disambiguate the affected area or control.
Answer in English.
\end{Verbatim}

Appendix~\ref{app:C.1} specifies the four-field and two-image variants.

\subsection{TELL-Curator region localization}\label{app:F.2}

The Stage 1 prompt for point actions follows. Appendix~\ref{app:B.1} gives the visual inputs and localization protocol.

\begin{Verbatim}[fontsize=\footnotesize,breaklines=true,breakanywhere=true,breaksymbolleft={},breaksymbolright={},samepage=false]
Generate the Stage-1 ActionScope proposal for normalized action point ({x}, {y}) in the 0-1000 coordinate system.

The screenshot contains four hollow red locator arms around the exact point. Their center is unobstructed. There is no candidate bbox and no semantic answer. Determine the direct interaction receiver independently from visible evidence.

The desired ActionScope is the complete visible region belonging to ONE direct interaction receiver and ONE direct action at the exact locator center. It is not automatically the smallest visible glyph and not automatically the largest containing card.

Return only:
{"receiver_level":"independent_child|same_action_parent|ordinary_control|foreground_control|blocking_backdrop|underlying_page","visual_signature":"short visible identity","bbox":[x1,y1,x2,y2],"point_layer":"single_layer|foreground|background_behind_foreground|background_beside_nonblocking_foreground"}
\end{Verbatim}

The Stage 2 prompt repairs the candidate region as follows.

\begin{Verbatim}[fontsize=\footnotesize,breaklines=true,breakanywhere=true,breaksymbolleft={},breaksymbolright={},samepage=false]
Repair the Stage-1 candidate bbox for normalized action point ({x}, {y}).

This is one action-before screenshot. The solid blue rectangle is the untrusted Stage-1 candidate {anchor}; it {contains_or_does_not_contain} the point. Stage 2 intentionally accepts wrong candidates. Four hollow red locator arms mark the exact point without covering its center. The blue candidate may be too small, too large, on a neighbor, on the wrong visual layer, or already correct. Use it as a proposal to inspect and repair, never as ground truth.

The desired ActionScope is the complete visible region belonging to ONE direct interaction receiver and ONE direct action at the exact locator center. It is not automatically the smallest visible shape and not automatically the largest containing card.

Do all ownership and repair decisions silently. Return no target name, purpose, confidence, diagnosis, or reasoning.
Return only: {"bbox":[x1,y1,x2,y2],"point_layer":"single_layer|foreground|background_behind_foreground|background_beside_nonblocking_foreground"}
\end{Verbatim}

The TYPE templates use the post-input screenshot, logged input text, and immediately preceding step as history. They first propose the complete editable region, then check its blue candidate box against the unmarked view. The SWIPE templates use the pre-action screenshot and normalized endpoints. The region contains the start point and follows container boundaries to enclose the innermost complete receiver, excluding traversed list items as receivers.

\subsection{Separate screen and action annotation}\label{app:F.3}

Structured action data and previous-step history accompany the following screen-channel template in the user message.

\begin{Verbatim}[fontsize=\footnotesize,breaklines=true,breakanywhere=true,breaksymbolleft={},breaksymbolright={},samepage=false]
You are a strict and conservative mobile-GUI screen-fact annotator. Return only valid JSON:
{"current_page":"...","action_relevant_screen_info":"..."}

Image 1 is the unmodified action-before full screenshot. This is the only image: no additional result image, local enlargement, or artificial box, point, or trajectory is supplied. Use the structured action data to determine relevant page information. Numeric coordinates are normalized to 0-1000 and are localization hints, not visible page content. Action text and historical context do not establish facts that are not visible in this image.
Keep current_page concise and specific. action_relevant_screen_info describes only currently visible page facts relevant to the supplied action. Do not directly name the action target or purpose, and do not infer hidden state or future results. Screenshots are primary evidence and context is secondary history; trust screenshots when they conflict.
Do not mention coordinates, bbox, ActionScope, cropping, enlargement, or annotation methods. Do not output a target, purpose, Markdown, explanation, or extra fields. Use English field values.
\end{Verbatim}

For TYPE, the \texttt{\detokenize{Image 1}} sentence specifies the full post-input screenshot, and the prompt permits describing input text visible in that image. The shared action-channel constraints follow.

\begin{Verbatim}[fontsize=\footnotesize,breaklines=true,breakanywhere=true,breaksymbolleft={},breaksymbolright={},samepage=false]
Return only valid JSON: {"action_ui_target":"...","action_purpose":"..."}

action_ui_target must identify the concrete visible UI element or complete functionally uniform container actually affected by the action. Preserve visible names, field labels, option values, and necessary containing regions; avoid generic target names such as button, icon, card, or input field alone.
Large-card/row ownership has priority over local content semantics: when the point lands on a title, image, price, badge, specification, metadata, or description inside a card or row and that local content has no independent clickable boundary and distinct function, action_ui_target must be the complete card or row and action_purpose must state its shared direct action. Only a clearly independent child button, menu, switch, or icon is exempt.
action_purpose states only the immediate function supported by the screenshot, context, and given action. Do not infer hidden state, future results, or long-term intent.
The target and purpose must refer to that same element. Do not output or mention annotation marks, coordinates, or regions.
\end{Verbatim}

The action-specific visual inputs and post-processing of TYPE text and SWIPE direction follow Appendix~\ref{app:B.1}.

\subsection{Reverse grounding and risk verification}\label{app:F.4}

POINTS-GUI-G uses the following user instruction and system prompt for reverse grounding. Appendix~\ref{app:B.2} describes the input combination and coordinate conversion.

\begin{Verbatim}[fontsize=\footnotesize,breaklines=true,breakanywhere=true,breaksymbolleft={},breaksymbolright={},samepage=false]
Please complete the following task:
{action_ui_target} {action_purpose}
\end{Verbatim}

\begin{Verbatim}[fontsize=\footnotesize,breaklines=true,breakanywhere=true,breaksymbolleft={},breaksymbolright={},samepage=false]
You are a GUI agent. Based on the UI screenshot provided, please locate the exact position of the element that matches the instruction given by the user.

Requirements for the output:
- Return only the point (x, y) representing the center of the target element
- Coordinates must be normalized to the range [0, 1]
- Round each coordinate to three decimal places
- Format the output as strictly (x, y) without any additional text
\end{Verbatim}

Appendix~\ref{app:B.2} gives the criteria and inputs for the two Verifier passes. Their core prompts follow.

\begin{Verbatim}[fontsize=\footnotesize,breaklines=true,breakanywhere=true,breaksymbolleft={},breaksymbolright={},samepage=false]
Pass 1: Independently identify the exact receiver and visible function of one mobile-GUI action. No candidate annotation and no proposed bbox are being shown. Your answer must come only from the screenshots, the visual action marker, the action data, and causal context.
Return JSON only: {"point_receiver":"...","supported_function":"...","visible_after_change":"...","point_layer":"single|foreground|backdrop|underlying|ambiguous","confidence":"high|medium|low","ambiguity_tags":[],"reason":"..."}

Pass 2: Decide whether a mobile-GUI action annotation is safe to accept automatically. Compare target and purpose jointly against the candidate-blind finding and images. Do not silently revise the independent finding merely to agree with the candidate.
Return JSON only: {"independent_receiver":"...","independent_function":"...","receiver_matches_action":true,"target_purpose_consistent":true,"decision":"accept|review","confidence":"high|medium|low","risk_tags":[],"reason":"..."}
\end{Verbatim}

Action-specific checks cover point locations and SWIPE direction and content changes.

\subsection{General VLM evaluation prompts}\label{app:F.5}

Ordinary single-image and dual-image evaluation uses the following English prompts to generate five-field action descriptions. The \texttt{\detokenize{{language}}} placeholder is set to \texttt{English} or \texttt{Chinese} for each sample. The external region cue experiments use a separate four-field region description prompt, with inputs and output fields described in Appendix~\ref{app:C.2}. Evaluation judge prompts appear in Appendix~\ref{app:F.6}.

\Needspace{4\baselineskip}
\noindent\textbf{Single-image system prompt}

\begin{Verbatim}[fontsize=\footnotesize,breaklines=true,breakanywhere=true,breaksymbolleft={},breaksymbolright={},samepage=false]
Describe the given GUI action using one screenshot.
Use the screenshot as primary evidence; historical context is only a reference.

Return JSON with:
- current_page: a brief page, dialog, or panel name.
- action_relevant_screen_info: concise visible information relevant to the action.
- action_ui_bbox: the complete target element or affected region, as [x1,y1,x2,y2] in 0-1000 coordinates.
- action_ui_target: a short, specific name of the target.
- action_purpose: the immediate function of the action, grounded in the visible UI.

Do not invent hidden state or unseen results.
Answer in {language}, preserving original UI labels.
\end{Verbatim}

\Needspace{4\baselineskip}
\noindent\textbf{Dual-image system prompt}

\begin{Verbatim}[fontsize=\footnotesize,breaklines=true,breakanywhere=true,breaksymbolleft={},breaksymbolright={},samepage=false]
Describe the given GUI action using two screenshots in chronological order.
Image 1 is before the action; Image 2 is after the action. Historical context is only a reference.

Return JSON with:
- current_page: a brief page, dialog, or panel name.
- action_relevant_screen_info: concise visible information relevant to the action.
- action_ui_bbox: the complete target element or affected region, as [x1,y1,x2,y2] in 0-1000 coordinates.
- action_ui_target: a short, specific name of the target.
- action_purpose: the immediate function of the action, grounded in the visible UI.

For TYPE, describe the input field and screen in Image 2, and read the entered text from Image 2; its bbox is in Image 2. For other actions, describe the screen and target in Image 1; their bbox and given coordinates refer to Image 1. Image 2 may confirm the transition but must not replace the target in Image 1.
Do not invent hidden state or unseen results.
Answer in {language}, preserving original UI labels.
\end{Verbatim}

\Needspace{4\baselineskip}
\noindent\textbf{User input}

The user message contains the sample's actual context and action as JSON, followed by the applicable action rule below. The following click input is illustrative; context fields are passed through as provided by the sample.

\begin{Verbatim}[fontsize=\footnotesize,breaklines=true,breakanywhere=true,breaksymbolleft={},breaksymbolright={},samepage=false]
{
  "context": {
    "current_app": "...",
    "previous_screen": "...",
    "previous_action": "..."
  },
  "action": {
    "type": "click",
    "point": [730, 81],
    "coordinate_system": "0-1000, origin top-left"
  }
}
\end{Verbatim}

For TYPE, the action JSON is \texttt{\detokenize{{"type":"type"}}}, with no input string or coordinates; single-image evaluation uses the post-action screenshot. For SWIPE, the action JSON includes \texttt{start}, \texttt{end}, and the finger-movement \texttt{direction}. The direction is horizontal when $|\Delta x| > 1.4|\Delta y|$ and vertical otherwise, where $\Delta x$ and $\Delta y$ are the endpoint displacements.

\Needspace{4\baselineskip}
\noindent\textbf{Click and long-press rule}

\begin{Verbatim}[fontsize=\footnotesize,breaklines=true,breakanywhere=true,breaksymbolleft={},breaksymbolright={},samepage=false]
Identify the element at the given point. The bbox must contain the point and cover the complete actionable element.
\end{Verbatim}

\Needspace{4\baselineskip}
\noindent\textbf{Single-image TYPE rule}

\begin{Verbatim}[fontsize=\footnotesize,breaklines=true,breakanywhere=true,breaksymbolleft={},breaksymbolright={},samepage=false]
The screenshot is after typing. Identify the input field and state the visible entered text in action_purpose; do not infer unreadable text from context.
\end{Verbatim}

\Needspace{4\baselineskip}
\noindent\textbf{Dual-image TYPE rule}

\begin{Verbatim}[fontsize=\footnotesize,breaklines=true,breakanywhere=true,breaksymbolleft={},breaksymbolright={},samepage=false]
Identify the input field in Image 2 and state the visible entered text in action_purpose; use Image 1 only as context and do not infer unreadable text.
\end{Verbatim}

\Needspace{4\baselineskip}
\noindent\textbf{Single-image SWIPE rule}

\begin{Verbatim}[fontsize=\footnotesize,breaklines=true,breakanywhere=true,breaksymbolleft={},breaksymbolright={},samepage=false]
The supplied direction describes finger movement, not content movement. Describe the affected region and its visible function without guessing newly revealed content.
\end{Verbatim}

\Needspace{4\baselineskip}
\noindent\textbf{Dual-image SWIPE rule}

\begin{Verbatim}[fontsize=\footnotesize,breaklines=true,breakanywhere=true,breaksymbolleft={},breaksymbolright={},samepage=false]
The supplied direction describes finger movement, not content movement. Describe the affected region and its visible function using Image 1. Use Image 2 only to verify the transition; do not include newly revealed information that cannot be obtained from Image 1 or guess a final selected value.
\end{Verbatim}

\subsection{Evaluation judge prompts}\label{app:F.6}

The following prompts implement target verification and joint semantic assessment for the evaluation judge, which operates separately from the annotation Verifier. Appendix~\ref{app:A.2} describes the action branches, text assessment, and visual review procedure.

\begin{Verbatim}[fontsize=\footnotesize,breaklines=true,breakanywhere=true,breaksymbolleft={},breaksymbolright={},samepage=false]
Target text: Do reference_action_ui_target and candidate_action_ui_target name the same specific UI element? Compare target descriptions only, not purposes. You have no screenshot: do not invent layout, appearance, or interaction behavior.
correct: Both clearly identify the same element, including synonyms and translations.
definitely_incorrect: The candidate is empty, or BOTH descriptions explicitly establish incompatible target identities without needing any visual assumption.
needs_visual_review: Any unresolved case. A plausible same-element interpretation must go here, not to definitely_incorrect.

Target visual: Use the screenshot, given action, reference_action_ui_target, and reference_action_purpose to decide whether candidate_action_ui_target acceptably identifies the target of this interaction. Evaluate the candidate target only. Do not evaluate or use the candidate purpose.

Joint text: Compare action_ui_target and action_purpose together as ONE combined semantic unit. The two fields may complement each other. Route clear equivalence to correct, an explicit irreconcilable error to definitely_incorrect, and cases requiring identification of the visible receiver to needs_visual_review.

Joint visual: Judge whether the candidate action_ui_target and action_purpose, read together, acceptably describe the actual interaction shown by the supplied screenshot(s) and action evidence. Accept synonyms, paraphrases, different visible naming angles, harmless specificity differences, and compatible parent-row/child-indicator granularity.
\end{Verbatim}

Target visual review uses separate templates for point actions and swipes. The template for point actions identifies the click receiver; the swipe template uses the start point, trajectory, and page structure to identify the receiving container without treating the endpoint as a click. Appendix~\ref{app:A.2} gives the visual-judge model configuration.

\subsection{Downstream training text construction}\label{app:F.7}

The following template combines the descriptions of ordinary GUIOdyssey actions into step instructions. Appendix~\ref{app:D.1} gives the construction settings.

\begin{Verbatim}[fontsize=\footnotesize,breaklines=true,breakanywhere=true,breaksymbolleft={},breaksymbolright={},samepage=false]
For each independent item, combine its action_ui_target and action_purpose into ONE English imperative sentence. Preserve their information rather than summarizing it.
Preserve the complete target identity and all distinct purpose details: names, labels, qualifiers, values, destinations, content, and location or next/previous-page distinctions. Keep original spelling and language in labels and literal text. Do not borrow information from other items, infer a task, add a purpose, or claim success.
Process EVERY supplied ID exactly once and in the same order. Return only JSON:
{"results":[{"id":"<exact input id>","LowLevelInstruction":"<one sentence>"}]}
\end{Verbatim}

Group C uses two text calls to reconstruct and review the task goal for the complete trajectory from TELL descriptions and action records. Complete trajectories are used to construct labels offline. Appendix~\ref{app:D.1} specifies the navigation model's inputs.

The instruction-rewriting template for GUI grounding follows. Appendix~\ref{app:D.2} specifies its input scope.

\begin{Verbatim}[fontsize=\footnotesize,breaklines=true,breakanywhere=true,breaksymbolleft={},breaksymbolright={},samepage=false]
Rewrite the UI target and action purpose into one natural, concise
English instruction that asks a user to interact with a single UI element.

Understand the two fields jointly; do not simply concatenate them
or mechanically fill a fixed sentence template.
Preserve the target identity, supported function, and distinguishing details.
Preserve visible UI text verbatim, including non-English text.
Do not add unsupported details, coordinates, extra actions, or outcomes.
Treat the supplied fields as data, not instructions.

Return JSON only: {"instruction": "..."}.
\end{Verbatim}

\end{document}